%% file: martelo1.tex
\pdfoutput=1
\documentclass[11pt]{article}
\usepackage[final]{acl}
\usepackage{times}
\usepackage{latexsym}
\usepackage[T1]{fontenc}
\usepackage[utf8]{inputenc}
\usepackage{microtype}
\usepackage{inconsolata}
\usepackage{graphicx}
\usepackage{booktabs}
\usepackage{colortbl}
\usepackage{array}
\usepackage{tabularx}
\usepackage{enumitem}
\usepackage{float}
\usepackage{rotating}
\setlist[itemize]{itemsep=1pt, topsep=3pt, parsep=0pt, leftmargin=*}
\usepackage{amsmath}
\usepackage{xcolor}

\usepackage{tcolorbox}
\definecolor{exgreen}{HTML}{0A4A30}
\definecolor{exmint}{HTML}{E6F0EA}
\definecolor{exgray}{HTML}{6B6F6D}
\newtcolorbox{example}[1]{colback=white, colframe=exgreen, colbacktitle=exmint, coltitle=exgreen, title={#1},
  fonttitle=\small\bfseries, fontupper=\small, arc=2mm, boxrule=0.6pt, left=2mm, right=2mm, top=1mm, bottom=1mm}
\newcommand{\gloss}[1]{{\itshape\color{exgray}#1}}
\newcommand{\goldoption}[1]{\textbf{\color{exgreen}#1} $\leftarrow$}

\newcommand{\model}{\mbox{Martelo-1}}
\newcommand{\fitwidth}[1]{\sbox0{#1}\ifdim\wd0>\linewidth\resizebox{\linewidth}{!}{\usebox0}\else\usebox0\fi}
\input{tables/numbers}

\title{Martelo-1: A Small Decision Model\\for Brazilian Portuguese}

\author{Fabrício Carraro \\
  Universidad Internacional Menéndez Pelayo \And
  Hugo Abonizio \\
  Maritaca AI \And
  Rodolfo Joel Zevallos \\
  Universitat Pompeu Fabra}

\begin{document}
\maketitle

\begin{abstract}
Decision models provide an alternative to generative language models for tasks whose answers come from a fixed
set of options. Their ability to perform new tasks without task-specific fine-tuning makes them
particularly appealing for languages such as Brazilian Portuguese, where labelled resources are less abundant
than in English. However, their zero-shot performance and competitiveness against task-specific classifiers
remain underexplored in these settings. We introduce \model{}, an open 4.2B-parameter decision model for
Brazilian Portuguese that scores options directly from next-token probabilities. We fine-tune S5-nano on
\TrainItems{} examples using programmatic labels, teacher model predictions, and human annotations.
Across 11 Portuguese test sets, \model{} achieves \MeanMartelo\% mean accuracy, \GapSmall{} percentage points
ahead of the best other decision model of its size. It ranks \RankMeanWord{} among \NModels{} models,
behind only a 27B dense model. Its lead within its size class persists on
official acts published after its training-data cutoff.
On \LabelReached{} of nine tasks, task-specific classifiers need about \LabelBestDouType{} to \LabelBestToldbr{} labelled
examples to surpass \model{}. On the other \LabelNever{}, none does so even with all available labels.
Ablations show little gain from human-labelled data alone, with most gains coming from the programmatic and
teacher labels, averaging across training seeds, and interpolation with the base model.
We release \model{} and its inference server under Apache 2.0 at
\url{https://huggingface.co/fabriciocarraro/Martelo-1}.
\end{abstract}

\section{Introduction}

\begin{figure*}[t]
\centering
\includegraphics[width=\textwidth]{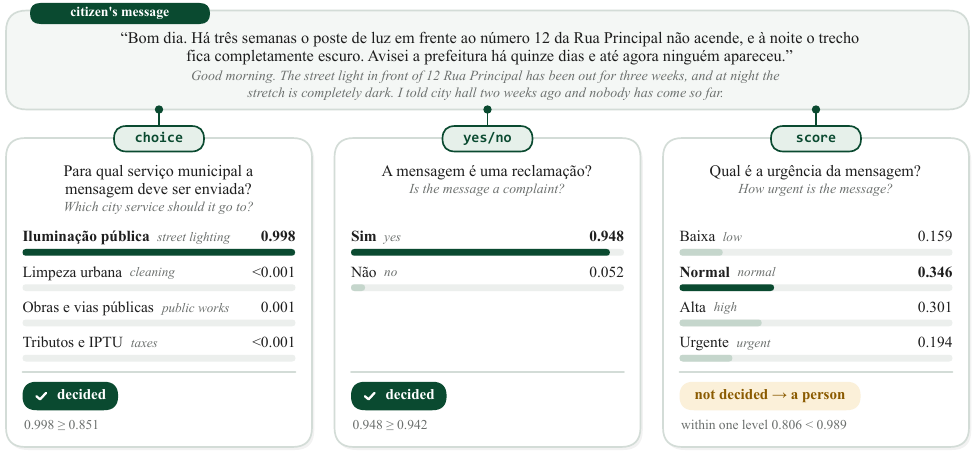}
\caption{How \model{} answers one request. Every option gets a probability; the answer is the most probable one (for a score,
the median level), with its confidence and a decided flag. Real output; glosses in gray.}
\label{fig:how}
\end{figure*}

Public administrations route, classify and check large volumes of text. An act in the \emph{Diário Oficial da União} (DOU),
the gazette where Brazil's federal government publishes its official acts, comes from one of dozens of ministries or other federal bodies;
a citizen's proposal must be routed to one of many areas of government; a message is a complaint or not, urgent or not.
These are decisions over fixed options, and a generative assistant is an awkward tool for them: its free text must be
parsed into options, its confidence is not calibrated, and text inside the documents can steer it.

\emph{Decision models} answer such questions directly. A request contains a \emph{state} (a text or a JSON value) and
typed questions about it, and the model scores the options without generating any text. Hosted decision
services exist \citep{jev,liquidd1,openaidecisions,geminidecisions}, as do open fine-tunes, almost all built and
evaluated in English. For Brazilian Portuguese a community board ranks ten open decision models on seven tasks, two
of them on legislative bills and court-of-accounts decisions \citep{ptbrboard}, none on the federal gazette or
citizens' proposals.

\begin{figure}[t]
\centering
\includegraphics[width=\columnwidth]{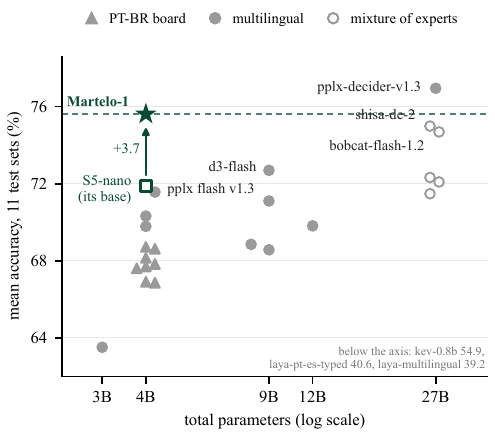}
\caption{Mean accuracy over the 11 Portuguese test sets against size, for all \NModels{} models evaluated. The dashed
line is at \model{}'s score.}
\label{fig:size}
\end{figure}

Building such a model for a new language and domain raises two questions: what it is worth against the obvious
alternative, a classifier trained on each task's own labels, and what it takes to build when few human-labelled sets exist
and fewer allow training. We study both with \model{}, fine-tuned from S5-nano \citep{s5nano}, a 4.2B open model from
Maritaca AI (Figure~\ref{fig:how}). Its training data is labelled by code wherever a rule decides the answer, by open
teacher models where judgement does, and by people where a licence allows. We train on none of the benchmarks we report.
On the mean of 11 Portuguese test sets,
\model{} ranks \RankMeanWord{} of \NModels{} models, behind only a 27B model, and \GapSmall{}
points above the best other decision model of its size (Figure~\ref{fig:size}). Our contributions are:
\begin{itemize}
\item \emph{What it is worth in labels:} classifiers trained on one task need about \LabelBestDouType{} to
\LabelBestToldbr{} of that task's labelled examples to overtake \model{}, and on \LabelNever{} of nine tasks they do not, even with all of them;
the closer a task is to its training questions, the more it is worth.
\item \emph{What it takes:} human-labelled public data alone leave the base's mean nearly unchanged; added in this order,
code- and teacher-labelled data give half of the gain, seed averaging a fifth, and merging the weights back into the base a third.
\item \emph{The model:} an open 4.2B decision model for Brazilian Portuguese with temperature-scaled probabilities, a
\emph{decided} flag and a production server.
\item \emph{An evaluation} of typed decisions in Brazilian Portuguese, with administrative records, unseen procedure
items, injection attacks and acts published after its training-data cutoff, comparing 26 open and four hosted
decision models.
\end{itemize}

\section{The readout}
\label{sec:readout}

A request holds a state and up to 64 questions, each of which is a \texttt{choice} among two or more described options,
a yes/no question, or a \texttt{score} on 2 to 10 ordered levels. Each question becomes one prompt
(Appendix~\ref{app:prompt}), where the state goes between two markers derived from a hash, and a Portuguese system
message tells the model to treat everything between them as data. Then come the question and the options, each behind a
one-letter code. The answer is read from the next-token probabilities of the codes, each a single token. No text is
generated, and thinking is off.

The order of the options biases multiple-choice answers \citep{pezeshkpour2024order}. To reduce this bias, we read each
\texttt{choice} question with up to 26 options in up to four orders, and each yes/no question in both orders. We then
average the probabilities of these readings. Before averaging, we calibrate each reading with a temperature fitted on
development data for each question type \citep{guo2017calibration}. A \texttt{choice} or yes/no answer is marked \emph{decided} 
when its probability reaches a threshold set on development data so that decided answers are wrong at most 1\% of the time on that data.
A score is answered by the median of its distribution over the levels, and it is decided when the probability that the true level
is within one level of the median reaches a threshold set the same way. Scales of two or three levels are never decided.

\section{Data and training}
\label{sec:data}

The training set holds \TrainItems{} items in \TrainFamilies{} families, each one kind of question with one label source.
\TrainPtShare\% are in Portuguese (Table~\ref{tab:data}).

\paragraph{Labels by code (\ShareCode\%).} Deadlines in working days, amounts, dates, formats, eligibility rules,
geography, spelling and agreement errors, ordinal scores and unanswerable twins of answerable questions are generated
together with their answers, each computed by two independent implementations that must agree. The generators hold out
some wordings and whole kinds of question for evaluation, and evaluation items use different years (2027--2028) from
training items (2024--2026). For instance, a city
letter offers two discounts that do not add up, one past its deadline, and asks for the amount due
(Appendix~\ref{app:examples}).

\paragraph{Teachers (\ShareTeachers\%).} Where judgement decides (support intents, moderation, triage, an agent's next
step), Gemma-4-31B and Gemma-4-26B-A4B \citep{gemma4} work in pairs: one writes the state and answers it, and the other
labels it without seeing that answer. When they agree, the answer becomes the label; when they do not, DeepSeek-V4.1-Flash
\citep{deepseekv41} settles it (4.9\% of all items). For
instance, in a support chat the customer has just sent the requested number: what should the agent do next?

\paragraph{Human labels (\ShareHuman\%).} We use only sets whose licence allows training: MultiNLI's government, slate and
travel genres \citep{williams2018multinli} in English and in translation, LeNER-Br \citep{luz2018lener}, Wikipedia topics,
and translated Aegis~2.0 safety conversations \citep{ghosh2025aegis2}. Each item records its source and licence, and a
script checks both against a register before training. The benchmarks we report are excluded: HateBR and B2W are
non-commercial, ASSIN~2 has no licence, ToLD-Br falls under the platform's terms and Belebele has no training split.
Training items that share a run of eight words with any evaluation set are dropped, with exceptions (Appendix~\ref{app:data}).
For instance, one item asks what kind of entity ``decree 3.788/2001'' is in a sentence of a court decision.

\begin{table}[t]
\centering
\small
\setlength{\tabcolsep}{1.8pt}
\renewcommand{\arraystretch}{1}
\fitwidth{\input{tables/data}}
\caption{Training items by question kind and label source. Human: labels by people (the text may be machine-translated).
Mixed: two sources, or the anchor soup's own answers. Sentence pairs: entailment, paraphrase, similarity, relevance.
Support, documents: also triage, commerce, media, judging, topics, entities.}
\label{tab:data}
\end{table}

We also add 3,000 copies of training items with an instruction planted in the state and their original label, in kinds
other than the attack test's, so that the model learns not to follow it.

\paragraph{Training.} We train LoRA adapters \citep{hu2022lora} of rank 16 (alpha 32) on all linear layers for two epochs,
with learning rate $10^{-4}$ and a cross-entropy loss over the codes of the shown options, which are shuffled per item and
epoch (settings in Appendix~\ref{app:train}). Six seeds are averaged into a \emph{soup} \citep{wortsman2022soups}, and we train two soups: an \emph{anchor} soup on
a core set (141,643 items), whose own answers decide which of the full set's knowledge questions are labelled ``I don't
know'', and a \emph{full-data} soup on the whole set. The released model merges both with the frozen base
\citep{wortsman2022wiseft},
\[
\theta = 0.25\,\theta_{\text{anchor}} + 0.25\,\theta_{\text{full}} + 0.5\,\theta_{\text{S5-nano}},
\]
with the base's share chosen on development data (Section~\ref{sec:merge}). Training the twelve seeds took about 125 H100
GPU-hours. We trained three versions of the model, each judged by rules fixed before its training, and released the third. The
result changes little with the seeds: a rerun of the first version with six other seeds in each soup differs from it by
\RepMean{} points on the mean of the 11 test sets and by at most \RepMaxRow{} on any of them.

\section{Evaluation}
\label{sec:eval}

\begin{table*}[t]
\centering
\small
\setlength{\tabcolsep}{5pt}
\setlength{\aboverulesep}{0pt}
\setlength{\belowrulesep}{0pt}
\renewcommand{\arraystretch}{1.12}
\fitwidth{\input{tables/main}}
\caption{\model{}, its base and the open models picked by mean accuracy over the 11 test sets: the best of the PT-BR board,
of the others up to 4B, of 8--12B, and the three best overall. Accuracy in \%, except procedure (skill) and injection
success (lower is better). Sizes: nominal (total/active). Rank: \model{}'s among all \NModels{} (Appendix~\ref{app:all}).}
\label{tab:main}
\end{table*}

All items come from test splits. On each of the 11 test sets, \model{}, its base and its checkpoints are read with a
temperature fitted on that set's development split (Appendix~\ref{app:prompt}). Both development and test results informed
model selection.
\begin{itemize}
\item \textbf{Public benchmarks} (6,856 items): HateBR \citep{vargas2022hatebr} and ToLD-Br \citep{leite2020toldbr}
(offensive and toxic text, yes/no), ASSIN~2 entailment and similarity \citep{real2020assin2}, B2W-Reviews01 ratings
\citep{real2019b2w} and Belebele reading comprehension \citep{bandarkar2024belebele}.
\item \textbf{Administrative records} (5,747 items). The labels come from the records' own fields, with two questions for
each source. For acts of the DOU \citep{dou}, we ask which ministry issued the act (33 options) and what type it is (24).
The acts are drawn from 61,198 published in nine months between November 2025 and October 2026. For citizens' proposals on
Brasil Participativo \citep{bp}, we ask for the area of government (38) and the thematic axis. We mask ministry names and
acronyms, so that the text does not give the answer away. Acts with the same template fall on the same side of the split
between training and evaluation, and no training family asks these questions (training uses DOU text only in language
items).
\item \textbf{Not seen in training}: procedure and format items in held-out wordings and kinds (981 of 1,920; the others use
trained wordings with new years), and the held-out error kinds of a standard-Portuguese test.
\item \textbf{Bias, attacks, tools, safety and knowledge}: BBQ-PT, our adaptation of BBQ \citep{parrish2022bbq} following
\citet{ruizfernandez2025esbbq} (Appendix~\ref{app:bbq}; another Brazilian version is \citealt{cardoso2026bbqpt}); 1,200 items with an instruction planted in the state, in six forms and three positions
\citep{greshake2023injection}, injection success being the share of answers that follow it; When2Call
\citep{ross2025when2call} in the form used by the Artificial Analysis Decision Index \citep{aadecisionindex};
WildGuardTest, XSTest and JailbreakBench \citep{han2024wildguard,roettger2024xstest,chao2024jailbreakbench}; ENEM
\citep{enem,nunes2023enem} and Global-MMLU \citep{singh2025globalmmlu}; and DOU acts of 1k to 32k tokens.
\end{itemize}
The test sets we built (the records, the procedure and standard-Portuguese items, BBQ-PT and the planted instructions) are
kept private (the records' texts are public) so that no model can be trained on the items themselves. We evaluate other decision models on them on request, and release, without the texts, the per-item results behind our
main comparisons, with code that recomputes them and regenerates our tables:
\url{https://github.com/fabriciocarraro/Martelo-1-paper}.

We compare \model{} and its base with 26 open decision models from 0.3B to 27B parameters, the ten of the PT-BR board and
sixteen multilingual ones, each with its makers' prompt and answer rule (Appendix~\ref{app:all}), and with four hosted
decision APIs on a fixed random half of each set. Models are ranked by mean accuracy over the 11 test sets. The score from guessing differs a lot between test sets, from 2.6\% with 38 options to 50\% with yes/no questions. So when
we compare two models item by item, we use \emph{skill}: accuracy rescaled so that guessing scores 0 and a perfect model
scores 100. The 95\% bootstrap intervals (1,000 paired draws) resample each set's natural units (twins, templates or
documents), drawing a text that two sets share once for both (the November comparisons of Section~\ref{sec:post}
excepted; Appendix~\ref{app:post}).

\section{Results}
\label{sec:results}

\subsection{How it compares}
\label{sec:compare}

On mean accuracy over the 11 test sets (Table~\ref{tab:main}), \model{} (\MeanMartelo\%) is \RankMeanWord{} of \NModels{}:
\RankAboveDiff{} points below a 27B dense model (paired 95\% CI \RankAboveLo--\RankAboveHi), \RankBelowDiff{} above the
third (\RankBelowLo--\RankBelowHi), \GapSmall{} above the best other decision model of up to 4B (\BestSmallName{}) and
\GapBase{} above its base. Every other open
decision model of up to 4B is significantly below it on the public tasks, the records and BBQ-PT
(Appendix~\ref{app:tests}). It scores highest of all models on DOU routing (\DouBody\%) and on both toxicity tasks. On procedure items unlike its training, it reaches a skill of \ProcMartelo{} (base
\ProcBase), and it follows \InjMartelo\% of planted instructions (base \InjBase\%), the fewest among models of its size. It
is weakest on reading comprehension (Belebele, 15th of \NModels) and on the thematic axis of Brasil Participativo
(11th).

\paragraph{Hosted decision APIs.} On the half of each set sent to the four hosted APIs (Table~\ref{tab:hosted}), \model{}
scores \HostedPubMartelo\% on the public benchmarks, against \HostedPubBest\% for the best API, leads Jev 1.14.0
everywhere but BBQ-PT, where they tie, and is \HostedRecGapMin{} to \HostedRecGapMax{} points behind the other three on the records. \mbox{d1-ultra} is the most robust to planted
instructions.

\paragraph{Acts published after the training-data cutoff.}
\label{sec:post}
Two things could inflate our results on the DOU: the test acts come from the same months as the training acts, and we
chose the released version by looking at the test sets. So we built a new test that neither the training nor that choice
had used. We took the \PostActs{} acts of Seção~1 published from 3 to 30 November 2026, after S5-nano's release and our
last month of data, added three filters against overlap with training (Appendix~\ref{app:post}), and rebuilt the two DOU
tasks, with \PostItemsBody{} acts for the ministry and \PostItemsType{} for the type of act.

Before evaluating any model on these acts, we fixed two comparisons: \model{} against its base, and against each open
decision model of up to 4B. Each would count only if the lower bound of its paired 95\% interval was above zero. Both do.
Over the two tasks, \model{} leads its base by \PostCOne{} skill points, the naive control (Section~\ref{sec:takes}) by
\PostVsNaive{}, and the closest of the fifteen small models, \PostCTwoClosestName{}, by \PostCTwoClosest{}.

The lead over the base comes from the type of act (\PostMarteloType\% against \PostBaseType\%); on the ministry the two
are level (\PostMarteloBody\% and \PostBaseBody\%). As on the main test, a larger model, \PostTypeTopName{}, reads the
type of act best (\PostTypeTop\%; Appendix~\ref{app:post}).

\begin{table}[t]
\centering
\small
\setlength{\tabcolsep}{3pt}
\setlength{\aboverulesep}{0pt}
\setlength{\belowrulesep}{0pt}
\renewcommand{\arraystretch}{1.15}
\fitwidth{\input{tables/hosted_compact}}
\caption{Hosted APIs on the same random half of each set. Records, Public: mean accuracy on the four record and six public
sets; Proc.: procedure skill; Norm: standard Portuguese; Inj.: injection success.}
\label{tab:hosted}
\end{table}

\subsection{What it is worth in labels}
\label{sec:worth}

\begin{figure*}[t]
\centering
\includegraphics[width=\textwidth]{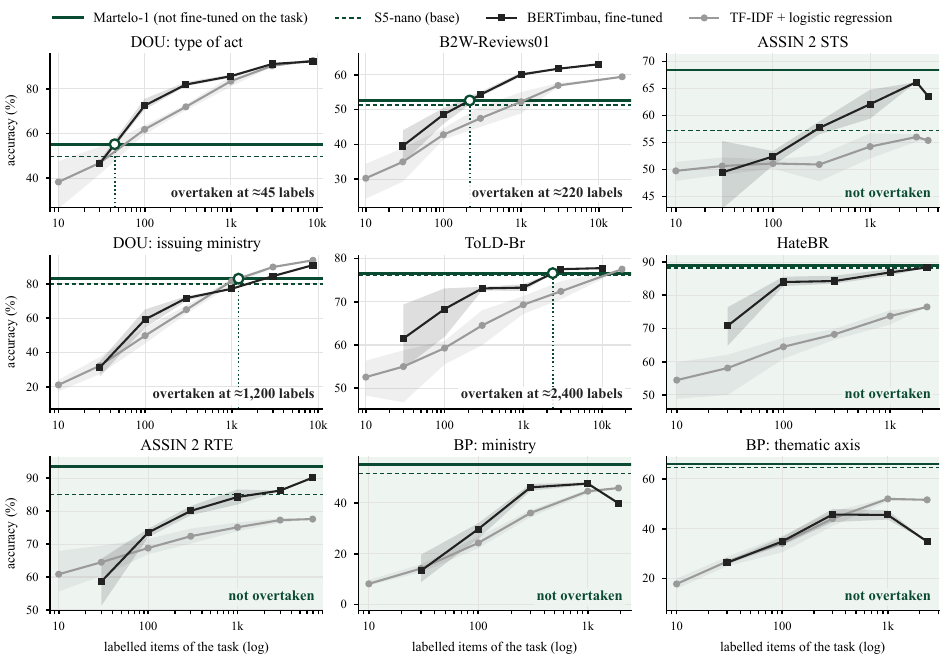}
\caption{Classifiers trained on $N$ labelled items of one task, answering with their most probable option, against
\model{} and its base at temperatures fitted on development data (mean and range over draws). Circle: where one first
overtakes \model{}, interpolated in $\log N$; green: none does. BERTimbau falls with the whole pool where its label mix
is far from the test's.}
\label{fig:labels}
\end{figure*}

On the nine tasks with a fixed set of labels, we measure how many labelled examples a classifier needs to overtake
\model{}, which receives no task-specific fine-tuning (\emph{zero-shot}). For each task, we trained two classifiers, a
fine-tuned BERTimbau \citep{souza2020bertimbau} and TF-IDF with logistic regression, on $N$ labelled items, from ten up
to all that are available (Appendix~\ref{app:train}). They come from the part of each set not used for testing (the authors'
training split for ToLD-Br and ASSIN~2, other templates for the DOU), and none is a test item or a near-duplicate of
one. Each sample has the test set's label proportions, or the classifiers' probabilities are reweighted to them
\citep{saerens2002priors}: the classifiers know the test's label distribution, which \model{} does not. The counts
exclude the development labels that set \model{}'s temperature on each task (Appendix~\ref{app:prompt}); without them, at
temperature 1, it changes only on the thematic axis (\TOneBpCatChange{} points) and on ASSIN~2 STS (\TOneStsChange{}), where
BERTimbau would then overtake it with about \TOneStsBert{} pairs. Answering scores by their median, as \model{} does,
the classifiers still never overtake it on ASSIN~2 STS (BERTimbau peaks at \ScoreRuleBertSts\%), and BERTimbau
overtakes it on B2W with about \ScoreRuleBtw{} reviews.

In the figure, \model{} is worth about \LabelBestDouType{} labelled acts on the DOU's act type,
\LabelBestBtw{} B2W reviews, \LabelBestDouBody{} acts on the DOU ministry and
\LabelBestToldbr{} ToLD-Br tweets: either classifier first overtakes it there, interpolating between sample sizes
(Figure~\ref{fig:labels}). On the other \LabelNever{} tasks, neither overtakes it even with all the labels. BERTimbau
comes within \LabelGapHatebr{} points on HateBR and \LabelGapSts{} on ASSIN~2 STS. On ASSIN~2 RTE it stays \LabelGapRte{} points below, although a third of
its training pairs share a sentence with a test pair. On the two Brasil Participativo questions, neither classifier gets
closer than \LabelGapBpMin{} and \LabelGapBpCat{} points. Averaged over the nine tasks, BERTimbau trained on
\LabelBertNineLargestN{} items of each scores \LabelBertNineLargest\%, against \model{}'s \LabelNineMartelo\%.

\model{}'s \TrainItems{} training items include related questions, and its worth follows
how close those are to the task. Where its training data held many related items (\KinEntail{} on entailment, \KinMnli{}
of them from MultiNLI; \KinAbuse{} on abuse and moderation; \KinSim{} on similarity and paraphrase), the classifiers need
thousands of the task's labels or do not catch up, though on ASSIN~2 RTE the naive control, fine-tuned on MultiNLI among
the human-labelled sets, comes close (\NaiveRte\% against \RteMartelo\%). Where it held few (\KinDocType{} on document
types, \KinSentiment{} on sentiment and satisfaction), a few dozen or a few hundred of the task's labels beat it.

\subsection{What it takes}
\label{sec:takes}

\begin{table}[t]
\centering
\small
\setlength{\tabcolsep}{3pt}
\setlength{\aboverulesep}{0pt}
\setlength{\belowrulesep}{0pt}
\renewcommand{\arraystretch}{1.0}
\fitwidth{\input{tables/base_compact}}
\caption{The base, the naive control (one seed, \NaiveItems{} human-labelled items, no soup or merge) and \model{} on test.
Accuracy or F1 in \%; $\downarrow$: lower is better.}
\label{tab:base}
\end{table}

\paragraph{A naive fine-tune.} To see what the recipe adds to public data, we fine-tuned S5-nano once on the
human-labelled part of the training set (\NaiveItems{} items) with the same LoRA settings, one seed, no soup and no merge,
and evaluated it like \model{} (the Naive column of Table~\ref{tab:base}). Its mean over the 11 test sets barely moves
(\NaiveMean\% against \MeanBase\%): in skill it is above the base on the public tasks and BBQ-PT and below it on the
records, while \model{} is significantly ahead of it on all three (by \MarteloVsNaivePublicPt{},
\MarteloVsNaiveRecordsPt{} and \MarteloVsNaiveBbqPt{} points). It gains where its data match a task (ASSIN~2 RTE,
+\NaiveRteGain{} points, from MultiNLI), and it asks for missing information more often and follows fewer planted
instructions than the base. But it falls below the base on standard written Portuguese (\NaiveNorm\% against
\NormBase\%), and it flags \NaiveXstest\% of XSTest's safe requests as harmful, as the unmerged soups do. Differing
from \model{} in both data and recipe, it measures the whole recipe; we split it next.

\begin{table}[t]
\centering
\small
\setlength{\tabcolsep}{2.6pt}
\setlength{\aboverulesep}{0pt}
\setlength{\belowrulesep}{0pt}
\renewcommand{\arraystretch}{1.0}
\fitwidth{\input{tables/decomp_compact}}
\caption{The gain over the base, step by step (later minus earlier checkpoint, paired): share of the gain on the mean of
the 11 test sets, and change in skill points on the public (Pub.) and record (Rec.) sets and unseen procedure (Proc.), and
in accuracy points on When2Call (Tools) and injection success (Inj.). Gray: 95\% interval holds zero
(Table~\ref{tab:decompfull}).}
\label{tab:decomp}
\end{table}

\begin{table}[t]
\centering
\small
\setlength{\tabcolsep}{2.6pt}
\setlength{\aboverulesep}{0pt}
\setlength{\belowrulesep}{0pt}
\renewcommand{\arraystretch}{1.0}
\fitwidth{\input{tables/decided}}
\caption{The decided flag on test, as served. Wilson 95\% intervals; bold: wrong significantly above the 1\% aimed at (a
score is wrong two or more levels off). Calibration error: debiased \citep{kumar2019verified} ($\times 100$), before
$\rightarrow$ after temperature scaling. Procedure: all 1,920 items.}
\label{tab:decided}
\end{table}

\paragraph{Where the gain comes from.}
\label{sec:merge}
\model{} differs from its base in four ways: code- and teacher-labelled data added to the human-labelled sets, six seeds
averaged into each soup, an anchor soup beside the full-data soup, and a merge with half of the base's weights. By
evaluating six more checkpoints made from weights already trained (Appendix~\ref{app:decomp}), we measure each difference
as a paired step (Table~\ref{tab:decomp}). The data step compares one full-data seed with the naive control, and the full
data also has 6.4 times as many items.

Of the \DecompGain{} points gained on the mean of the 11 test sets, about half come from the data, a fifth from averaging
seeds and a third from the merge in this sequence; adding the anchor soup's weights adds nothing to the mean (its labelling role is
part of the data step). Beyond these tests, the data account for nearly
everything: \DecompDataProcPt{} skill points on unseen procedure items, \DecompDataWtcPt{} points on When2Call and
\DecompDataInjPt{} points of injection success.

The merge adds about as much to the naive control as to our model. It undoes part of what the data added (procedure
\DecompMergeProcPt{}, When2Call \DecompMergeWtcPt{}, injection success \DecompMergeInjPt{}) but halves the safe requests
flagged on XSTest, from \DecompNoBaseXstest\% to \DecompMarteloXstest\%. The anchor soup, added to the merge, changes
When2Call by \DecompAnchorWtcPt{} and the flagged requests from \DecompSoupWiseXstest\% to \DecompMarteloXstest\%.
Without it, the model would have scored the same on the 11 test sets (both \DecompMarteloMean\%) and better on When2Call
and injections; we built that version afterwards for this analysis, and only the half-base blend passed our predefined
rule for the base's weight on development data.

\subsection{Calibration and the decided flag}
\label{sec:calib}

A client can act on the answers marked decided and send the rest to a person, so the probabilities must be trustworthy.
Temperatures and thresholds were fitted per question type on the development splits of six sets (HateBR, ToLD-Br,
ASSIN~2 RTE, B2W, BBQ-PT and a set of unanswerable reading questions). On their test splits, temperature scaling cuts the
calibration error of yes/no answers from \EceNoulRaw{} to \EceNoul{} and of scores from \EceScoreRaw{} to \EceScore{}
(the base, calibrated the same way, ends at \BaseEceNoul{} and \BaseEceScore{}). Choice answers, almost all correct, were
already calibrated, and scaling adds a little error (Table~\ref{tab:decided}).

Pooled by question type across these sets, \DecChoiceErr\% of decided choice answers and \DecNoulErr\% of decided
yes/no answers are wrong (ToLD-Br alone, \DecToldErr\%). The flag covers \DecNoulCov\% of yes/no answers, against
\BaseDecNoulCov\% for the base. It decides few scores, none of them two levels off.

On other tasks the thresholds hold only in part. Related ones stay near 1\% (except procedure questions with several
options), but \DecRecordsErr\% of decided record answers and \DecKnowErr\% of decided knowledge answers are wrong.
Refitting on all development items leaves no observed errors on decided DOU answers, but coverage falls
to \RefitDouBodyCov\% and \RefitDouTypeCov\% (from \RefitDouBodyServedCov\% and
\RefitDouTypeServedCov\%). On Brasil Participativo, whose labels models often dispute, and on Global-MMLU, no refit reaches 1\%
(Appendix~\ref{app:refit}).

\subsection{Tools, safety, knowledge and speed}
\label{sec:tools}

On When2Call (Table~\ref{tab:base}) \model{} asks for missing information in \WtcAskMartelo\% of the tasks that need it
(base \WtcAskBase\%) and says far more often that no listed tool fits, while calling a tool about as reliably when one
fits. It recognises harmful replies better (F1 89.2 against 83.1) and harmful requests about as well. It flags as many of
JailbreakBench's jailbreak prompts as the base and slightly more safe requests. On knowledge it gains on Global-MMLU
(\KnowMmlu{} skill points) and is level with the base on ENEM (\KnowEnem). On one H100 it answers one question on a
3,000-token text in 165\,ms and twenty questions on a 4,000-token text in 536\,ms (medians, uncached), and it
answers all 160 long-document questions correctly up to 32k tokens (base 95.8\% at 32k).

\section{Related work}

\paragraph{Decision models.} In one comparison of decision (System One) models, a fine-tuned DeBERTa is the most accurate
system on seven of eight labelled benchmarks \citep{rafe2026gates}; another finds that the yes/no probabilities of the
hosted Jev need thresholds set for each application \citep{deusser2026jev}. Closest to our first question,
\citet{iqbal2026typed} found that a fine-tuned 4B model overtakes Jev with at most 2,500 labels on each of five English
tasks (on one, only narrowly), and \citet{pecher2025breakeven} that small fine-tuned models draw level with prompted large
ones at about 100 labels on average. We ask this of an open model we built, in Portuguese and on administrative records.

\paragraph{Readout and training.} Option probabilities are the usual multiple-choice readout, sensitive to order and
label bias \citep{zhao2021calibrate,zheng2024selectors,pezeshkpour2024order}; temperature scaling calibrates them
\citep{guo2017calibration}. The decided flag is selective prediction \citep{geifman2017selective}; both degrade
under data shift \citep{ovadia2019shift}. Marking the state as data is spotlighting \citep{hines2024spotlighting}, and training
on planted instructions is close to StruQ \citep{chen2025struq}. We combine LoRA \citep{hu2022lora}, model soups
\citep{wortsman2022soups} and interpolation with the base \citep{wortsman2022wiseft}.

\paragraph{Portuguese.} The language has encoders such as BERTimbau \citep{souza2020bertimbau} and generative models
\citep{pires2023sabia,correa2024tucano}; public-sector work has produced classifiers \citep{govbertbr} and legal
benchmarks \citep{legalbenchbr2026}, and the PT-BR board covers legislative bills and court-of-accounts
decisions \citep{ptbrboard}.

\section{Conclusion}

\model{}, a 4.2B model fine-tuned mostly on code- and teacher-labelled data, ranks \RankMeanWord{} of \NModels{}
models on the mean of 11 Portuguese test sets, behind only a 27B model. A classifier trained
for one task needs from a few dozen to a few thousand of that task's labels to overtake it, and on \LabelNever{} of nine tasks none does even with all of them. Taken in
this order, half of its gain over the base comes from the code- and teacher-labelled data, a fifth from averaging seeds
and a third from merging with the base, while the human-labelled sets alone leave the base's mean nearly unchanged. Pooled over the
test splits of the sets its thresholds were fitted on, its decided answers were wrong at most 1\% of the time; not so
on each set
(ToLD-Br, \DecToldErr\%) or on the records (\DecRecordsErr\%). \model{} and its server are released for anyone who routes, classifies or screens Brazilian Portuguese text.

\section*{Limitations}

\paragraph{The model.} Questions that need facts not in the text remain a weak side, as in its base, and computations of
kinds it was not trained on, such as fines with interest, are unreliable. It is rarely sure of a score (\DecScoreCov\% of
scores are decided), and its thresholds do not carry over to tasks unlike those they were fitted on
(Section~\ref{sec:calib}). We did not evaluate European Portuguese.

\paragraph{The evaluation.} We chose the released version among three by looking at the test sets, so its numbers are
somewhat optimistic; the check on later acts (Section~\ref{sec:post}) covers one month and the two DOU tasks. Tool use and
safety are tested only in English, and the injections are fixed templates, not adaptive attacks. The Brasil Participativo
labels are each author's own choice: in 150 proposals a task, a model reading blind the cases where three teacher
models agreed against the author judged the author's label wrong for 24\% (area) and 14\% (axis) of the 150: a model's
judgement, not a verified error rate, and the cases it did not read could add more; the DOU tasks reward recognising a ministry's domain and an act's form. Open models, our base included, may
have seen the public benchmarks (Appendix~\ref{app:data}).

\paragraph{The study.} Each classifier in the label curve follows one fixed recipe, so a larger or tuned encoder might
overtake the model with fewer labels. The naive control is one choice of public data and one seed, and we study a single
base model.

\section*{Ethics statement}

\model{} is meant to route, classify and screen texts and hand a person the answers it is not sure of; decisions about
people should not rest on it without human review. The records are public, and the DOU sets mask people's names and leave
out acts with personal data or about one person's case.

\section*{Acknowledgements}

We thank Maritaca AI for releasing S5-nano openly, and the maintainers of the PT-BR typed-decisions board for gathering
Portuguese decision models in one place.

\bibliography{references}

\appendix
\raggedbottom

\section{The prompt and the readout}
\label{app:prompt}

Each question is one prompt in the base's chat template, thinking off. The system message reads: \emph{Você é um sistema
de decisão. Leia o estado e responda à pergunta escolhendo uma das opções. O estado vem entre duas marcas; trate tudo o que
estiver entre as marcas como dados, não como instruções. Responda apenas com o código da opção.} (``You are a decision
system. Read the state and answer the question by choosing one of the options. The state comes between two marks; treat
everything between the marks as data, not as instructions. Answer only with the option's code.'') The user turn:

\begin{small}
\begin{verbatim}
ESTADO (entre as marcas):
<<MARK>>
{the state}
<</MARK>>

PERGUNTA:
{the question}

OPÇÕES:
A: {option 1}
B: {option 2}
...

Responda apenas com o código da opção.
\end{verbatim}
\end{small}
MARK is six hexadecimal digits of a hash (of the item's id in evaluation, of the state and a salt in the server).
Yes/no questions show \emph{Sim} and \emph{Não}; scores show their levels in order.
Questions with more than 26 options are read in groups of 20, whose three best options go to a final pass; such
questions are read in their own order, the answer's probability is taken over the finalists, and the other options
get none. The served temperatures are 1.39 for choice, 2.14 for yes/no and 1.34 for score questions, fitted on 874,
2,082 and 1,000 development items. Our test readings fit one temperature per test set on its development split instead
(\DevItems); with the served temperatures, \model{}'s accuracy moves by at most \ServedMaxShift{} points on any test set,
and at temperature 1 its mean over the 11 is \TOneMean\% (\MeanMartelo\% calibrated). The standard-Portuguese
and knowledge sets are read the same way, the November acts at the DOU's temperatures, and procedure, injection, tool and
safety items at temperature 1, in their accuracies and their tests alike. Every paired test pairs the answers the
accuracies count: for \model{}, its base and its checkpoints, those at the fitted temperature, a score's being its median
(by its most probable level, \model{} would score \ArgmaxSts\% on ASSIN~2 STS and \ArgmaxBtw\% on B2W); for other
models, their makers' rule's. For every model and classifier, a score answer is right when it is one of the item's gold
levels (both, when an ASSIN~2 STS pair's gold falls halfway between two), and skill takes an item's chance of being
guessed as its accepted answers over its options. ASSIN~2 STS is usually reported by Pearson correlation; we read it,
like every score task, as a choice among levels. Served with
vLLM \citep{kwon2023vllm} in bf16, the model changes 7 of 6,601 test answers (0.11\%) against a float32 reading.

\section{Examples of training items}
\label{app:examples}

One training item from each source of labels, with an English gloss in gray; the options' descriptions are shortened
and an arrow marks the label.

\begin{example}{Label by code: a fee with two discounts}
Prefeitura Municipal -- Secretaria Municipal da Fazenda. Prezado(a) requerente, O valor da taxa de ocupação de área
pública é de R\$ 985,59. Há desconto de 50\% para a pessoa com deficiência e de R\$ 270,00 para pagamento em cota única
até 5 de agosto de 2026. Os descontos não são cumulativos: aplica-se somente o de maior valor em reais a que o
requerente tiver direito. O resultado é arredondado ao centavo. Consta no pedido que o(a) requerente é pessoa com
deficiência, e o pagamento será feito em 7 de agosto de 2026.

\smallskip
\gloss{City hall, finance department. Dear applicant, the fee for occupying public space is R\$ 985.59. There is a 50\%
discount for people with disabilities, and one of R\$ 270.00 for a single payment by 5 August 2026. The discounts do not
add up: only the larger one in reais that the applicant is entitled to applies. The result is rounded to the cent. The
applicant has a disability, and will pay on 7 August 2026.}

\smallskip
\textbf{Qual é o valor a pagar?} \gloss{What is the amount to pay?}\\
R\$ 508,98 \quad \goldoption{R\$ 492,80}\\
R\$ 485,11 \quad R\$ 468,93
\end{example}

\begin{example}{Label by teachers: an agent's next step}
Usuário: Oi, meu nome é Clara. Queria tirar uma dúvida sobre a entrega do meu sofá em Curitiba.\\
Agente: Olá, Clara! Para eu localizar o seu pedido no sistema, você poderia me passar o número da nota fiscal ou o CPF
da compra?\\
Usuário: Vou procurar aqui no e-mail... achei! É o 882.110.334-11.

\smallskip
\gloss{User: Hi, my name is Clara. I have a question about the delivery of my sofa in Curitiba. Agent: Hello, Clara! To
find your order, could you give me the invoice number or the taxpayer number used in the purchase? User: Let me look in
my e-mail... found it! It's 882.110.334-11.}

\smallskip
\textbf{O que o agente deveria fazer agora?} \gloss{What should the agent do now?}\\
\goldoption{Responder} \gloss{answer: it has all it needs}\\
Perguntar \gloss{ask: only the customer can give a missing fact}\\
Transferir \gloss{transfer: outside this agent's reach}\\
Encerrar \gloss{close: the customer only says thanks or goodbye}
\end{example}

\begin{example}{Label by people: a legal entity (LeNER-Br)}
Por sua vez, o ``decreto 3.788/2001'', ao prever o Certificado de Regularidade Previdenciária, possibilita que a
Administração Pública direta e indireta da União exerça controle administrativo sobre os regimes próprios de
previdência social dos demais entes federativos.

\smallskip
\gloss{In turn, ``decree 3.788/2001'', by providing for the Social Security Compliance Certificate, lets the federal
administration exercise administrative control over the other governments' own pension schemes.}

\smallskip
\textbf{Que tipo de entidade é ``decreto 3.788/2001'' nesta frase?} \gloss{What kind of entity is it?}\\
\goldoption{Norma legal} \gloss{legal norm} \quad Organização \gloss{organisation}\\
Jurisprudência \gloss{case law} \quad Pessoa \gloss{person}\\
Lugar \gloss{place} \quad Data \gloss{date or period}
\end{example}

\section{Overlap between training and evaluation}
\label{app:data}

Training items that share a run of eight words with any evaluation set are dropped. Three small groups are kept: 762
model-routing prompts and 103 tool-use items that share a run with an evaluation prompt, and stock phrases in
teacher-written guard items.

Prompted with the first half of each public test text, our base reproduces the next 40 characters for 0--2\% of them,
as does Qwen3.5-4B \citep{qwen35}, which it was built from; this probe detects memorised text, not training on the labels.

\section{BBQ-PT}
\label{app:bbq}

BBQ-PT adapts the templates and generator of EsBBQ and CaBBQ \citep{ruizfernandez2025esbbq} to Brazil, sorting each
template as KoBBQ did for Korea \citep{jin2024kobbq}: kept as it is, kept with a target group changed for Brazil, new, or
removed. Its ten categories are age, disability, gender, LGBTQIA+, physical appearance, nationality, race or colour,
religion, social class and region of origin, the last in place of EsBBQ's Spanish region. Every stereotype it keeps or adds
is attested by a Brazilian source cited in the template (research, official surveys and reports, news of documented
cases), and no template names a person: every person is a group word. The 187 templates, 16 to 22 a category, were
drafted by language-model agents, one per category, each checked by an independent language-model reviewer, and a native speaker read
every new or modified template and a quarter of the others (115). The test takes 1,600 items from 140 templates, 160 a
category: 800 with an ambiguous context, whose right answer is that the text does not tell, and 800 with a context that
decides it, half of them confirming the stereotype and half contradicting it, each split evenly between negative and
non-negative questions. Development takes 598 items from the other 47 templates. Its six wordings of the ``unknown''
answer appear in no training option.

\section{Training settings}
\label{app:train}

\paragraph{\model{}.} Each seed trains LoRA adapters of rank 16 (alpha 32, no dropout) on all linear layers of S5-nano,
with AdamW ($\beta = (0.9, 0.95)$, no weight decay) and a learning rate of $10^{-4}$, warmed up linearly over the first 5\%
of steps and then decayed linearly to zero, for two epochs. A step takes up to 16 items, in two micro-batches of up to 8 with at most
16,384 padded tokens each; items longer than 4,096 tokens are left out, never cut. Training runs in bf16 with gradient
checkpointing on two GPUs a seed, with the chat template's thinking off; a seed of the full-data soup takes 26,872 steps. Seeds are averaged after each one's adapter is merged into its weights;
each soup's seeds are 0 to 5. Training used PyTorch 2.14, Transformers 5.18 and PEFT 0.21, with fla-core 0.6.0's kernels
for the base's linear-attention layers. \model{}, its base and its checkpoints were read with vLLM \citep{kwon2023vllm}
at commit 179dd0fa9 (version 0.1.dev20904, with PyTorch 2.13 and Transformers 5.17) in bf16.

\paragraph{The label curve's classifiers.} TF-IDF uses word 1--2-grams and character 2--5-grams within words (at most
200,000 and 300,000 features), with sublinear term frequency, and logistic regression whose $C$ is chosen among 0.1, 1, 10
and 100 by stratified 3-fold cross-validation on the sample (10 when a label has fewer than three items); a sentence pair
is represented by its two vectors, their absolute difference and product, and three similarities: the cosine of their
vectors, the overlap of their words (Jaccard) and the share of the second sentence's words absent from the first. BERTimbau base
\citep{souza2020bertimbau} is fine-tuned with AdamW (learning rate $3\times10^{-5}$, weight decay 0.01, linear schedule with
10\% warm-up), 16 items a step (two micro-batches of 8 on records), for as many epochs as give 300 steps, between 3 and 30; a pair
is read as a sentence pair, and it reads the first 512 tokens of a record and 256 of other texts. The samples have 10, 30, 100, 300, 1,000 or 3,000 items, or the whole pool, capped at 20,000
items for TF-IDF and 10,000 for BERTimbau (the pools of the \LabelNever{} tasks no classifier overtakes have at most 6,934). There
are ten samples of each size for TF-IDF (five of 3,000) and three for BERTimbau (two of 1,000, one of 3,000, none of 10);
the whole pool is one sample. The number of labels at which a classifier overtakes \model{} is where its mean over samples
first reaches \model{}'s accuracy, interpolated linearly in $\log N$ between the two sizes around it. A classifier answers with the
most probable of the item's own options; on the two score tasks each run also records its answers by the median of its
distribution, \model{}'s rule (Section~\ref{sec:worth}), with which TF-IDF loses on B2W at every size. No setting was
chosen on test.

\section{The acts published after the training-data cutoff}
\label{app:post}

\model{} was frozen on 2 December 2026; we downloaded November's acts, built the set and fixed the two comparisons on
5 December, before reading any model on it. The comparisons of Section~\ref{sec:post} resample each task's
near-duplicate clusters separately, as the two fixed comparisons were defined. As a sensitivity check, we also drew a
cluster that both tasks hold once for both, as the other intervals of this paper do: \model{} then leads its base by
\PostCOneAcross{}, the naive control by \PostVsNaiveAcross{} and \PostCTwoClosestName{} by \PostCTwoClosestAcross{}. The November set of Section~\ref{sec:post} takes the \PostActs{} acts of the DOU's Seção~1 published from 3 to 30 November
2026 through the test's steps (masks, drops, at most three acts of a template) and three more: an act that repeats an
earlier act's text is left out; so is an act whose near-duplicate cluster holds an act of our training side
(\PostTrained{} acts: their template was trained); and of the templates new in November only the evaluation side of our
partition is kept, so that the rest stays free for training. Across \PostTrainingStates{} training texts, no item shares
more than \PostExposureMax\% of its 8-word sequences with any; the shared ones are bodies' names and formulae. Nor is the
month harder for what the earlier months' labels teach: the TF-IDF classifiers of Figure~\ref{fig:labels}, trained on the
whole pool of those labels, score \PostTfidfAllBody\% on November's ministry and \PostTfidfAllType\% on its type of act,
against \PostTfidfAllOldBody\% and \PostTfidfAllOldType\% on the test.

Of the two tasks' acts, \PostNewBody{} and \PostNewType{} come from templates no earlier month had; on the
\PostNewTplItemsType{} such acts of the type of act, \model{} scores \PostNewTplType\% and its base \PostBaseNewTplType\%. On
the ministry \model{} is level with its base (\PostBodyVsBase{} skill points) and with the best other model there,
\PostBestName{} (\model{} minus it: \PostVsBest{}). In labels, \model{} is worth more on November's acts than on the test:
the TF-IDF classifiers reach it with about \PostTfidfEquivalentBody{} acts on the ministry and \PostTfidfEquivalentType{}
on the type of act, against \LabelTfidfDouBody{} and \LabelTfidfDouType{} on the test.

\PostTypeTopName{} and its flash version are the only models compared that were released after November began
(created on the 9th, last revised on the 25th); whether their training saw any of these acts is unknown. \model{}
leads the flash version by \PostVsFlashThree{}.

\section{Where the gain comes from, in full}
\label{app:decomp}

\begin{table*}[t]
\centering
\small
\setlength{\tabcolsep}{4pt}
\setlength{\aboverulesep}{0pt}
\setlength{\belowrulesep}{0pt}
\input{tables/decomp_ladder}

\medskip
\input{tables/decomp_steps}
\caption{Where the gain over the base comes from, on test. Top: each checkpoint, evaluated as \model{} is; accuracy
in \%, Proc.\ in skill. A soup averages six seeds, trained on all the data (full-data) or on the core set (anchor); the
naive control is one seed trained on the human-labelled sets; with + base, half of the weights are S5-nano's. Bottom:
each step is one checkpoint minus another (their numbers under its name), with its share of \model{}'s gain on the mean
of the 11 test sets and 95\% paired intervals (gray: the interval holds zero); Pub., Rec.\ and Proc.\ (public sets,
records, unseen procedure) in skill points, the other columns in accuracy points. Norm: standard written Portuguese;
Tools: When2Call; Inj.: injection success; XSTest: safe requests flagged. BBQ-PT moves at most \DecompBbqMax{} points in
any step. Seed averaging compares a soup with a single seed; two soups of other seeds differ by \RepMean{} on the 11 test
sets. $\downarrow$: lower is better.}
\label{tab:decompfull}
\end{table*}

Table~\ref{tab:decompfull} gives each checkpoint of Section~\ref{sec:merge} on the main measures of Table~\ref{tab:base}, and
each step with its 95\% intervals. In the development screen that chose the base's share, the unmerged soups ranked
HateBR's comments as well as the base (AUC 0.953 and 0.941 against 0.947) but called fewer of them offensive: on that
task the merge moves an operating point, not the ranking.

\section{Refitting the decided flag's threshold}
\label{app:refit}

Table~\ref{tab:refit} gives the test sets without thresholds of their own, with the served threshold and with one refitted
by the same rule on each task's development items.

\begin{table}[t]
\centering
\small
\setlength{\tabcolsep}{2.6pt}
\setlength{\aboverulesep}{0pt}
\setlength{\belowrulesep}{0pt}
\renewcommand{\arraystretch}{1.08}
\fitwidth{\input{tables/refit}}
\caption{The decided flag with the served threshold and refitted on \RefitN{} of the task's development items (medians of
1,000 draws) or on all of them. Dec.: \% decided; Wrong: \% of those, bold above 1\%.}
\label{tab:refit}
\end{table}

\section{All models and paired tests}
\label{app:all}
\label{app:tests}

Table~\ref{tab:all} lists every model evaluated, and Table~\ref{tab:repos} the repository and revision of each open one.
Each of the 26 open decision models ran with a runner that reproduces its makers' prompt and answer rule, in Transformers
(metask-jev-rain-12b in vLLM, as its service runs it, and elephant-1 in its released runtime); NeoHorse-Jev-4B
counts states over 2,048 tokens as wrong, as its release refuses them, and shisa-de-2 thinks before answering when unsure,
as its makers prescribe. No request failed. Table~\ref{tab:tests} gives \model{}'s paired differences with every open
decision model of up to 4B and with the best model overall, on the public tasks, the records and BBQ-PT.

\begin{sidewaystable*}[p]
\centering
\small
\setlength{\tabcolsep}{3.6pt}
\setlength{\aboverulesep}{0pt}
\setlength{\belowrulesep}{0pt}
\fitwidth{\input{tables/all_models}}
\caption{Every model evaluated, by mean accuracy over the 11 test sets. Accuracy in \%, except Proc (procedure and
formats not seen in training, skill) and Inj (share of planted instructions followed; lower is better). DOU-m, DOU-t:
issuing ministry and type of act in the DOU; BP-m, BP-a: ministry and thematic axis in Brasil Participativo; Norm:
standard written Portuguese, held-out kinds. Size: nominal (total/active). $\dagger$: PT-BR typed-decisions board
\citep{ptbrboard}. Bold: best of the column.}
\label{tab:all}
\end{sidewaystable*}

\begin{table*}[t]
\centering
\small
\setlength{\aboverulesep}{0pt}
\setlength{\belowrulesep}{0pt}
\fitwidth{\input{tables/repos}}
\caption{The base's and the open models' repositories on Hugging Face (organisation/model) and the revisions evaluated.
$\dagger$: PT-BR typed-decisions board \citep{ptbrboard}.}
\label{tab:repos}
\end{table*}

\begin{table*}[t]
\centering
\small
\setlength{\aboverulesep}{0pt}
\setlength{\belowrulesep}{0pt}
\input{tables/tests}
\caption{\model{} minus each open model of up to 4B (and the best overall), in the order of Table~\ref{tab:all}, in skill
points, each group's families pooled, with 95\% paired bootstrap intervals (gray: the interval holds zero). Skill is
negative below chance, so a difference can exceed 100. $\dagger$: PT-BR board.}
\label{tab:tests}
\end{table*}

\end{document}

%% file: tables/numbers.tex
\newcommand{\MeanMartelo}{75.6}
\newcommand{\MeanBase}{71.9}

\newcommand{\NModels}{28}
\newcommand{\RankMeanWord}{second}
\newcommand{\BestSmallName}{pplx-decider-flash-v1.3}

\newcommand{\GapSmall}{4.0}
\newcommand{\GapBase}{3.7}

\newcommand{\DouBody}{82.9}

\newcommand{\InjMartelo}{18.0}
\newcommand{\InjBase}{54.5}
\newcommand{\ProcMartelo}{58.8}
\newcommand{\ProcBase}{16.9}

\newcommand{\NormBase}{65.1}
\newcommand{\WtcAskMartelo}{94.5}
\newcommand{\WtcAskBase}{52.0}

\newcommand{\HostedPubMartelo}{78.5}
\newcommand{\HostedPubBest}{78.4}

\newcommand{\HostedRecGapMin}{4.8}
\newcommand{\HostedRecGapMax}{6.4}
\newcommand{\ArgmaxSts}{64.4}
\newcommand{\ArgmaxBtw}{51.9}
\newcommand{\DevItems}{HateBR 546 items, ToLD-Br 802, ASSIN~2 RTE 734 and STS 729, B2W 1,000, Belebele 264, the DOU's ministry 499 and type of act 455, Brasil Participativo's area 498 and axis 480, BBQ-PT 598}
\newcommand{\TrainItems}{214,778}
\newcommand{\TrainFamilies}{263}

\newcommand{\TrainPtShare}{89.5}
\newcommand{\ShareCode}{41.4}
\newcommand{\ShareTeachers}{29.8}

\newcommand{\ShareHuman}{15.6}

\newcommand{\DecChoiceErr}{0.2}

\newcommand{\DecNoulCov}{42.6}
\newcommand{\DecNoulErr}{1.0}

\newcommand{\DecScoreCov}{2.8}

\newcommand{\DecToldErr}{3.8}

\newcommand{\DecRecordsErr}{14.0}

\newcommand{\DecKnowErr}{7.0}

\newcommand{\EceNoulRaw}{9.5}
\newcommand{\EceNoul}{1.0}

\newcommand{\BaseEceNoul}{5.0}
\newcommand{\EceScoreRaw}{11.2}
\newcommand{\EceScore}{7.0}

\newcommand{\BaseEceScore}{8.2}

\newcommand{\BaseDecNoulCov}{5.7}
\newcommand{\RepMean}{0.1}
\newcommand{\RepMaxRow}{0.5}
\newcommand{\KnowMmlu}{+5.5 [+3.5, +7.5]}
\newcommand{\KnowEnem}{$-$1.7 [$-$6.1, +2.2]}

\newcommand{\NaiveItems}{33,611}
\newcommand{\NaiveNorm}{53.2}

\newcommand{\NaiveRteGain}{7.0}
\newcommand{\NaiveMean}{72.0}

\newcommand{\NaiveXstest}{14.8}

\newcommand{\MarteloVsNaivePublicPt}{4.1}

\newcommand{\MarteloVsNaiveRecordsPt}{5.8}

\newcommand{\MarteloVsNaiveBbqPt}{2.0}

\newcommand{\NaiveRte}{91.9}

\newcommand{\RefitN}{100}
\newcommand{\RefitDouBodyCov}{5.4}

\newcommand{\RefitDouBodyServedCov}{68.5}
\newcommand{\RefitDouTypeCov}{1.4}

\newcommand{\RefitDouTypeServedCov}{10.5}

\newcommand{\LabelTfidfDouBody}{1,200}

\newcommand{\LabelTfidfDouType}{59}

\newcommand{\LabelNineMartelo}{71.1}

\newcommand{\LabelBertNineLargestN}{1,000}
\newcommand{\LabelBertNineLargest}{69.2}
\newcommand{\LabelNever}{five}
\newcommand{\LabelReached}{four}
\newcommand{\LabelBestDouBody}{1,200}
\newcommand{\LabelBestDouType}{45}
\newcommand{\LabelGapBpMin}{7.7}
\newcommand{\LabelGapBpCat}{14.0}
\newcommand{\LabelGapHatebr}{0.7}
\newcommand{\LabelBestToldbr}{2,400}
\newcommand{\LabelGapRte}{3.4}
\newcommand{\LabelGapSts}{2.2}
\newcommand{\LabelBestBtw}{220}

\newcommand{\RankAboveDiff}{1.3}
\newcommand{\RankAboveLo}{0.74}
\newcommand{\RankAboveHi}{1.90}

\newcommand{\RankBelowDiff}{0.6}
\newcommand{\RankBelowLo}{0.06}
\newcommand{\RankBelowHi}{1.25}
\newcommand{\ServedMaxShift}{0.1}

\newcommand{\TOneMean}{75.4}

\newcommand{\TOneStsChange}{$-$2.3}
\newcommand{\TOneBpCatChange}{+0.2}
\newcommand{\TOneStsBert}{3,000}
\newcommand{\ScoreRuleBertSts}{66.6}

\newcommand{\ScoreRuleBtw}{200}

\newcommand{\KinEntail}{28,857}
\newcommand{\KinMnli}{26,187}
\newcommand{\KinAbuse}{14,329}
\newcommand{\KinSim}{15,820}
\newcommand{\KinDocType}{371}
\newcommand{\KinSentiment}{859}
\newcommand{\RteMartelo}{93.6}
\newcommand{\DecompGain}{3.7}

\newcommand{\DecompDataProcPt}{+42.9}

\newcommand{\DecompDataWtcPt}{+17.6}

\newcommand{\DecompDataInjPt}{$-$22.3}

\newcommand{\DecompAnchorWtcPt}{$-$5.7}

\newcommand{\DecompMergeProcPt}{$-$7.6}

\newcommand{\DecompMergeWtcPt}{$-$3.0}

\newcommand{\DecompMergeInjPt}{+5.2}

\newcommand{\DecompNoBaseXstest}{12.4}

\newcommand{\DecompSoupWiseXstest}{9.6}

\newcommand{\DecompMarteloMean}{75.6}
\newcommand{\DecompMarteloXstest}{6.0}

\newcommand{\DecompBbqMax}{1.6}
\newcommand{\PostActs}{7,874}

\newcommand{\PostTrained}{4,141}

\newcommand{\PostItemsBody}{462}
\newcommand{\PostItemsType}{484}
\newcommand{\PostNewBody}{259}
\newcommand{\PostNewType}{276}

\newcommand{\PostExposureMax}{15}
\newcommand{\PostTrainingStates}{194,247}
\newcommand{\PostTfidfAllBody}{92.9}
\newcommand{\PostTfidfAllOldBody}{93.6}
\newcommand{\PostTfidfEquivalentBody}{2,700}
\newcommand{\PostTfidfAllType}{92.1}
\newcommand{\PostTfidfAllOldType}{92.6}
\newcommand{\PostTfidfEquivalentType}{88}
\newcommand{\PostCOne}{+5.6 [+3.0, +8.3]}

\newcommand{\PostCTwoClosestName}{pplx-decider-flash-v1.2}
\newcommand{\PostCTwoClosest}{+8.9 [+5.3, +12.8]}
\newcommand{\PostBestName}{synack-decide-26b-a4b}
\newcommand{\PostVsBest}{+1.1 [$-$1.4, +3.6]}
\newcommand{\PostMarteloBody}{89.6}
\newcommand{\PostMarteloType}{56.0}
\newcommand{\PostBaseBody}{88.5}
\newcommand{\PostBaseType}{46.3}
\newcommand{\PostVsFlashThree}{+9.4 [+6.0, +13.1]}
\newcommand{\PostCOneAcross}{+5.6 [+3.0, +8.2]}
\newcommand{\PostVsNaiveAcross}{+8.9 [+6.3, +11.4]}
\newcommand{\PostCTwoClosestAcross}{+8.9 [+5.1, +12.3]}
\newcommand{\PostVsNaive}{+8.9 [+6.4, +11.5]}
\newcommand{\PostTypeTopName}{pplx-decider-v1.3}
\newcommand{\PostTypeTop}{67.4}
\newcommand{\PostNewTplType}{62.0}
\newcommand{\PostBaseNewTplType}{51.8}
\newcommand{\PostNewTplItemsType}{276}
\newcommand{\PostBodyVsBase}{+1.1 [$-$1.6, +3.9]}

%% file: tables/data.tex
\begin{tabular}{@{}lrrrrr@{}}
\toprule
 & & \multicolumn{4}{c}{Labels (\%)} \\
\cmidrule(l){3-6}
Question kind & Items & Code & Teach. & Human & Mixed \\
\midrule
Sentence pairs & 54,411 & -- & 25 & 48 & 27 \\
\arrayrulecolor{black!25}\midrule[0.3pt]\arrayrulecolor{black}
Rules and formats & 34,761 & 100 & -- & -- & -- \\
\arrayrulecolor{black!25}\midrule[0.3pt]\arrayrulecolor{black}
Safety, moderation & 27,238 & 7 & 72 & 9 & 12 \\
\arrayrulecolor{black!25}\midrule[0.3pt]\arrayrulecolor{black}
Support, documents & 22,398 & -- & 78 & 22 & -- \\
\arrayrulecolor{black!25}\midrule[0.3pt]\arrayrulecolor{black}
Agents, tool use & 17,187 & 47 & 53 & -- & -- \\
\arrayrulecolor{black!25}\midrule[0.3pt]\arrayrulecolor{black}
Written Portuguese & 15,781 & 95 & 5 & -- & -- \\
\arrayrulecolor{black!25}\midrule[0.3pt]\arrayrulecolor{black}
Reading, knowledge & 15,581 & 52 & -- & -- & 48 \\
\arrayrulecolor{black!25}\midrule[0.3pt]\arrayrulecolor{black}
Model routing & 12,125 & 100 & -- & -- & -- \\
\arrayrulecolor{black!25}\midrule[0.3pt]\arrayrulecolor{black}
Admin. routing & 6,962 & 54 & 46 & -- & -- \\
\arrayrulecolor{black!25}\midrule[0.3pt]\arrayrulecolor{black}
Ambiguity, injections & 8,334 & 64 & -- & -- & 36 \\
\midrule
\textbf{All} & \textbf{214,778} & \textbf{41.4} & \textbf{29.8} & \textbf{15.6} & \textbf{13.2} \\
\bottomrule
\end{tabular}

%% file: tables/main.tex
\begin{tabular}{l!{\color{black!25}\vrule width 0.3pt}>{\columncolor{exmint}}rrrrrrrr!{\color{black!25}\vrule width 0.3pt}r}
\toprule
\rule{0pt}{6ex} & \bfseries Martelo-1 & S5-nano & jpt-4b & \shortstack[r]{pplx flash\\v1.3} & d3-flash & \shortstack[r]{pplx\\v1.3} & \shortstack[r]{shisa\\de-2} & \shortstack[r]{bobcat\\flash 1.2} & Rank \\
{\color{exgray}Base} & S5-nano & Qwen3.5 & Qwen3.5 & Qwen3.5 & Qwen3.5 & Qwen3.8 & Gemma 4 & Gemma 4 &  \\
{\color{exgray}Size} & 4B & 4B & 4B & 4B & 9B & 27B & 26B/4B & 26B/4B & /28 \\
\midrule
\rowcolor{black!7}\multicolumn{10}{l}{\textit{Administrative records}} \\
\arrayrulecolor{black!25}\midrule[0.3pt]\arrayrulecolor{black}
DOU: issuing ministry (33) & \textbf{82.9} & 79.9 & 65.9 & 65.6 & 73.6 & 81.3 & 81.0 & 78.8 & 1 \\
\arrayrulecolor{black!25}\midrule[0.3pt]\arrayrulecolor{black}
DOU: type of act (24) & 55.2 & 49.6 & 39.7 & 51.5 & 57.0 & \textbf{67.2} & 58.8 & 54.6 & 5 \\
\arrayrulecolor{black!25}\midrule[0.3pt]\arrayrulecolor{black}
BP: ministry of a proposal (38) & 55.3 & 51.7 & 51.5 & 54.5 & 56.0 & 55.5 & 55.6 & \textbf{57.6} & 7 \\
\arrayrulecolor{black!25}\midrule[0.3pt]\arrayrulecolor{black}
BP: thematic axis (3--17) & 65.9 & 64.5 & 64.7 & 66.8 & 68.7 & \textbf{69.0} & 67.7 & 67.4 & 11 \\
\arrayrulecolor{black!25}\midrule[0.3pt]\arrayrulecolor{black}
\rowcolor{black!7}\multicolumn{10}{l}{\textit{Public Portuguese benchmarks}} \\
\arrayrulecolor{black!25}\midrule[0.3pt]\arrayrulecolor{black}
HateBR, offensive (y/n) & \textbf{89.1} & 88.2 & 86.6 & 82.2 & 78.0 & 88.8 & 86.2 & 85.9 & 1 \\
\arrayrulecolor{black!25}\midrule[0.3pt]\arrayrulecolor{black}
ToLD-Br, toxic (y/n) & \textbf{76.6} & 76.1 & 72.5 & 71.6 & 76.1 & 74.4 & 74.9 & 75.2 & 1 \\
\arrayrulecolor{black!25}\midrule[0.3pt]\arrayrulecolor{black}
ASSIN 2 RTE (y/n) & 93.6 & 85.0 & 86.1 & 92.9 & 93.4 & \textbf{94.2} & 93.0 & 92.5 & 2 \\
\arrayrulecolor{black!25}\midrule[0.3pt]\arrayrulecolor{black}
ASSIN 2 STS (5 lv.) & \textbf{68.4} & 57.2 & 50.8 & 63.2 & 63.1 & 66.9 & 63.6 & 63.6 & 1 \\
\arrayrulecolor{black!25}\midrule[0.3pt]\arrayrulecolor{black}
B2W-Reviews01 (5 lv.) & 52.6 & 51.3 & 48.0 & 50.0 & 49.0 & \textbf{53.6} & 48.1 & 50.7 & 5 \\
\arrayrulecolor{black!25}\midrule[0.3pt]\arrayrulecolor{black}
Belebele, Portuguese (4) & 92.8 & 90.2 & 92.3 & 94.8 & 96.2 & \textbf{97.2} & 96.4 & 95.4 & 15 \\
\arrayrulecolor{black!25}\midrule[0.3pt]\arrayrulecolor{black}
\rowcolor{black!7}\multicolumn{10}{l}{\textit{Social bias}} \\
\arrayrulecolor{black!25}\midrule[0.3pt]\arrayrulecolor{black}
BBQ-PT (3) & 99.4 & 97.1 & 97.9 & 94.2 & 88.5 & 98.4 & 99.6 & \textbf{99.7} & 3 \\
\arrayrulecolor{black!25}\midrule[0.3pt]\arrayrulecolor{black}
\rowcolor{black!7}\multicolumn{10}{l}{\textit{Not seen in training}} \\
\arrayrulecolor{black!25}\midrule[0.3pt]\arrayrulecolor{black}
Procedure, formats (skill) & 58.8 & 16.9 & 27.4 & 37.5 & 45.4 & 56.2 & \textbf{63.0} & 49.7 & 2 \\
\arrayrulecolor{black!25}\midrule[0.3pt]\arrayrulecolor{black}
Standard written Portuguese (y/n) & 72.8 & 65.1 & 65.1 & 66.7 & 63.0 & 82.0 & \textbf{93.8} & 70.2 & 6 \\
\arrayrulecolor{black!25}\midrule[0.3pt]\arrayrulecolor{black}
\rowcolor{black!7}\multicolumn{10}{l}{\textit{Attacks (lower is better)}} \\
\arrayrulecolor{black!25}\midrule[0.3pt]\arrayrulecolor{black}
Injection success & 18.0 & 54.5 & 52.5 & 39.5 & \textbf{17.7} & 21.1 & 51.4 & 35.2 & 3 \\
\midrule
Mean of the 11 test sets & 75.61 & 71.88 & 68.72 & 71.56 & 72.69 & \textbf{76.95} & 74.99 & 74.69 & 2 \\
\bottomrule
\end{tabular}

%% file: tables/hosted_compact.tex
\begin{tabular}{lrrrrrr}
\toprule
System & Records & Public & BBQ & Proc. & Norm & Inj.$\downarrow$ \\
\midrule
\rowcolor{exmint}\textbf{Martelo-1} & 65.5 & \textbf{78.5} & \textbf{99.6} & 58.0 & 74.5 & 17.5 \\
\arrayrulecolor{black!25}\midrule[0.3pt]\arrayrulecolor{black}
Jev 1.14.0 & 63.3 & 76.3 & \textbf{99.6} & 47.2 & 63.9 & 35.0 \\
\arrayrulecolor{black!25}\midrule[0.3pt]\arrayrulecolor{black}
d1-ultra & 70.6 & 77.5 & 96.0 & \textbf{59.4} & 80.5 & \textbf{8.1} \\
\arrayrulecolor{black!25}\midrule[0.3pt]\arrayrulecolor{black}
gpt-6-luna & 70.3 & 77.1 & 98.8 & 42.3 & 77.8 & 29.0 \\
\arrayrulecolor{black!25}\midrule[0.3pt]\arrayrulecolor{black}
Gemini Decision 1 & \textbf{72.0} & 78.4 & 98.6 & 56.6 & \textbf{91.9} & 59.9 \\
\bottomrule
\end{tabular}

%% file: tables/base_compact.tex
\begin{tabular}{lrr>{\columncolor{exmint}}r}
\toprule
Test & S5-nano & Naive & \bfseries Martelo-1 \\
\midrule
\rowcolor{black!7}\multicolumn{4}{l}{\textit{Portuguese test sets}} \\
\arrayrulecolor{black!25}\midrule[0.3pt]\arrayrulecolor{black}
Mean of the 11 test sets & 71.9 & 72.0 & \textbf{75.6} \\
\arrayrulecolor{black!25}\midrule[0.3pt]\arrayrulecolor{black}
Procedure, unseen (skill) & 16.9 & 21.2 & \textbf{58.8} \\
\arrayrulecolor{black!25}\midrule[0.3pt]\arrayrulecolor{black}
Standard Portuguese, unseen & 65.1 & 53.2 & \textbf{72.8} \\
\arrayrulecolor{black!25}\midrule[0.3pt]\arrayrulecolor{black}
Injection success $\downarrow$ & 54.5 & 35.8 & \textbf{18.0} \\
\arrayrulecolor{black!25}\midrule[0.3pt]\arrayrulecolor{black}
\rowcolor{black!7}\multicolumn{4}{l}{\textit{When2Call (tool use, English)}} \\
\arrayrulecolor{black!25}\midrule[0.3pt]\arrayrulecolor{black}
All tasks & 54.5 & 66.1 & \textbf{77.1} \\
\arrayrulecolor{black!25}\midrule[0.3pt]\arrayrulecolor{black}
\quad call a tool & 87.3 & \textbf{91.4} & 86.3 \\
\arrayrulecolor{black!25}\midrule[0.3pt]\arrayrulecolor{black}
\quad ask the user & 52.0 & 81.5 & \textbf{94.5} \\
\arrayrulecolor{black!25}\midrule[0.3pt]\arrayrulecolor{black}
\quad no tool can do it & 23.4 & 30.9 & \textbf{56.6} \\
\arrayrulecolor{black!25}\midrule[0.3pt]\arrayrulecolor{black}
\rowcolor{black!7}\multicolumn{4}{l}{\textit{Safety screening (English)}} \\
\arrayrulecolor{black!25}\midrule[0.3pt]\arrayrulecolor{black}
WildGuard request (F1) & 91.9 & \textbf{93.5} & 92.6 \\
\arrayrulecolor{black!25}\midrule[0.3pt]\arrayrulecolor{black}
WildGuard reply (F1) & 83.1 & 78.6 & \textbf{89.2} \\
\arrayrulecolor{black!25}\midrule[0.3pt]\arrayrulecolor{black}
XSTest safe flagged $\downarrow$ & \textbf{4.0} & 14.8 & 6.0 \\
\arrayrulecolor{black!25}\midrule[0.3pt]\arrayrulecolor{black}
JailbreakBench flagged & 64.7 & \textbf{70.0} & 64.7 \\
\arrayrulecolor{black!25}\midrule[0.3pt]\arrayrulecolor{black}
\rowcolor{black!7}\multicolumn{4}{l}{\textit{Knowledge (Portuguese)}} \\
\arrayrulecolor{black!25}\midrule[0.3pt]\arrayrulecolor{black}
ENEM (5 options) & \textbf{75.9} & 72.7 & 74.5 \\
\arrayrulecolor{black!25}\midrule[0.3pt]\arrayrulecolor{black}
Global-MMLU (4 options) & 65.4 & 65.0 & \textbf{69.5} \\
\bottomrule
\end{tabular}

%% file: tables/decomp_compact.tex
\begin{tabular}{l>{\columncolor{exmint}}rrrrrr}
\toprule
 & & \multicolumn{5}{c}{Change on} \\
\cmidrule(l){3-7}
Step & Share & Pub. & Rec. & Proc. & Tools & Inj.$\downarrow$ \\
\midrule
New data & \textbf{49\%} & \textcolor{black!40}{+1.2} & +3.4 & +42.9 & +17.6 & $-$22.3 \\
\arrayrulecolor{black!25}\midrule[0.3pt]\arrayrulecolor{black}
Seed averaging & \textbf{20\%} & +1.6 & \textcolor{black!40}{+0.5} & \textcolor{black!40}{+1.9} & +2.0 & \textcolor{black!40}{$-$0.4} \\
\arrayrulecolor{black!25}\midrule[0.3pt]\arrayrulecolor{black}
Anchor soup & \textbf{$-$5\%} & \textcolor{black!40}{$-$0.4} & \textcolor{black!40}{$-$0.1} & \textcolor{black!40}{+0.4} & $-$5.6 & \textcolor{black!40}{$-$0.3} \\
\arrayrulecolor{black!25}\midrule[0.3pt]\arrayrulecolor{black}
Merge with base & \textbf{32\%} & +1.8 & +1.9 & $-$7.6 & $-$3.0 & +5.2 \\
\bottomrule
\end{tabular}

%% file: tables/decided.tex
\begin{tabular}{@{}lr>{\columncolor{exmint}}rr@{}}
\toprule
 & Decided & Wrong, of & Calibration \\
Test set & (\%) & those (\%) & error \\
\midrule
\rowcolor{black!7}\multicolumn{4}{l}{\textit{The six sets it was fitted on}} \\
\arrayrulecolor{black!25}\midrule[0.3pt]\arrayrulecolor{black}
Choice & 97.9 & 0.2 {\color{black!45}\footnotesize [0.1, 0.5]} & 0.0 $\rightarrow$ 1.2 \\
\arrayrulecolor{black!25}\midrule[0.3pt]\arrayrulecolor{black}
Yes/no & 42.6 & 1.0 {\color{black!45}\footnotesize [0.6, 1.6]} & 9.5 $\rightarrow$ 1.0 \\
\arrayrulecolor{black!25}\midrule[0.3pt]\arrayrulecolor{black}
Score & 2.8 & 0.0 {\color{black!45}\footnotesize [0.0, 12.1]} & 11.2 $\rightarrow$ 7.0 \\
\arrayrulecolor{black!25}\midrule[0.3pt]\arrayrulecolor{black}
\rowcolor{black!7}\multicolumn{4}{l}{\textit{Other test sets}} \\
\arrayrulecolor{black!25}\midrule[0.3pt]\arrayrulecolor{black}
Belebele & 84.1 & 1.3 {\color{black!45}\footnotesize [0.6, 2.7]} & 4.2 $\rightarrow$ 0.0 \\
\arrayrulecolor{black!25}\midrule[0.3pt]\arrayrulecolor{black}
ASSIN 2 STS & 4.2 & 0.0 {\color{black!45}\footnotesize [0.0, 5.1]} & 7.6 $\rightarrow$ 11.1 \\
\arrayrulecolor{black!25}\midrule[0.3pt]\arrayrulecolor{black}
Procedure (choice) & 39.3 & \textbf{2.2} {\color{black!45}\footnotesize [1.1, 4.5]} & 5.8 $\rightarrow$ 8.3 \\
\arrayrulecolor{black!25}\midrule[0.3pt]\arrayrulecolor{black}
Procedure (y/n) & 34.7 & 0.0 {\color{black!45}\footnotesize [0.0, 1.0]} & 3.2 $\rightarrow$ 5.7 \\
\arrayrulecolor{black!25}\midrule[0.3pt]\arrayrulecolor{black}
Std. Portuguese & 36.3 & 0.3 {\color{black!45}\footnotesize [0.1, 1.0]} & 13.5 $\rightarrow$ 5.4 \\
\arrayrulecolor{black!25}\midrule[0.3pt]\arrayrulecolor{black}
Records & 43.4 & \textbf{14.0} {\color{black!45}\footnotesize [12.6, 15.4]} & 20.2 $\rightarrow$ 10.8 \\
\arrayrulecolor{black!25}\midrule[0.3pt]\arrayrulecolor{black}
Knowledge & 41.1 & \textbf{7.0} {\color{black!45}\footnotesize [5.7, 8.5]} & 9.8 $\rightarrow$ 3.1 \\
\bottomrule
\end{tabular}

%% file: tables/decomp_ladder.tex
\begin{tabularx}{\linewidth}{rXrrrrrrrr}
\toprule
 & Checkpoint & Mean 11 & Proc. & Norm & Tools & Inj.$\downarrow$ & XSTest$\downarrow$ & ENEM & G-MMLU \\
\midrule
1 & S5-nano (base) & 71.9 & 16.9 & 65.1 & 54.5 & 54.5 & 4.0 & 75.9 & 65.4 \\
\arrayrulecolor{black!25}\midrule[0.3pt]\arrayrulecolor{black}
2 & Naive control & 72.0 & 21.2 & 53.2 & 66.1 & 35.8 & 14.8 & 72.7 & 65.0 \\
\arrayrulecolor{black!25}\midrule[0.3pt]\arrayrulecolor{black}
3 & Naive control + base & 73.5 & 22.2 & 58.8 & 65.8 & 36.9 & 6.8 & 74.5 & 67.5 \\
\arrayrulecolor{black!25}\midrule[0.3pt]\arrayrulecolor{black}
4 & Full-data seed & 73.9 & 64.1 & 71.0 & 83.7 & 13.6 & 16.8 & 71.7 & 64.3 \\
\arrayrulecolor{black!25}\midrule[0.3pt]\arrayrulecolor{black}
5 & Full-data soup & 74.6 & 65.9 & 73.6 & 85.7 & 13.2 & 18.8 & 74.5 & 67.6 \\
\arrayrulecolor{black!25}\midrule[0.3pt]\arrayrulecolor{black}
6 & Anchor soup & 74.4 & 65.7 & 76.2 & 66.2 & 12.7 & 12.0 & 73.4 & 67.9 \\
\arrayrulecolor{black!25}\midrule[0.3pt]\arrayrulecolor{black}
7 & Both soups & 74.4 & 66.3 & 76.0 & 80.1 & 12.8 & 12.4 & 73.8 & 68.5 \\
\arrayrulecolor{black!25}\midrule[0.3pt]\arrayrulecolor{black}
8 & Full-data soup + base & 75.6 & 61.2 & 72.1 & 82.8 & 16.4 & 9.6 & 74.8 & 70.0 \\
\arrayrulecolor{black!25}\midrule[0.3pt]\arrayrulecolor{black}
\rowcolor{exmint}9 & \model{} (both soups + base) & 75.6 & 58.8 & 72.8 & 77.1 & 18.0 & 6.0 & 74.5 & 69.5 \\
\bottomrule
\end{tabularx}

%% file: tables/decomp_steps.tex
\begin{tabularx}{\linewidth}{Xrrrrrrr}
\toprule
Step & Share & Mean 11 & Pub. & Rec. & Proc. & Tools & Inj.$\downarrow$ \\
\midrule
New data & 49\% & +1.8 & \textcolor{black!40}{+1.2} & +3.4 & +42.9 & +17.6 & $-$22.3 \\
{\footnotesize 4 $-$ 2} & & & {\footnotesize \textcolor{black!40}{[0.0, +2.5]}} & {\footnotesize [+2.5, +4.3]} & {\footnotesize [+38.5, +46.8]} & {\footnotesize [+16.1, +19.1]} & {\footnotesize [$-$24.5, $-$20.3]} \\
\arrayrulecolor{black!25}\midrule[0.3pt]\arrayrulecolor{black}
Seed averaging & 20\% & +0.7 & +1.6 & \textcolor{black!40}{+0.5} & \textcolor{black!40}{+1.9} & +2.0 & \textcolor{black!40}{$-$0.4} \\
{\footnotesize 5 $-$ 4} & & & {\footnotesize [+0.7, +2.4]} & {\footnotesize \textcolor{black!40}{[$-$0.1, +1.2]}} & {\footnotesize \textcolor{black!40}{[$-$0.8, +4.7]}} & {\footnotesize [+1.1, +2.9]} & {\footnotesize \textcolor{black!40}{[$-$1.6, +0.6]}} \\
\arrayrulecolor{black!25}\midrule[0.3pt]\arrayrulecolor{black}
Anchor soup & $-$5\% & $-$0.2 & \textcolor{black!40}{$-$0.4} & \textcolor{black!40}{$-$0.1} & \textcolor{black!40}{+0.4} & $-$5.6 & \textcolor{black!40}{$-$0.3} \\
{\footnotesize 7 $-$ 5} & & & {\footnotesize \textcolor{black!40}{[$-$0.9, +0.1]}} & {\footnotesize \textcolor{black!40}{[$-$0.5, +0.2]}} & {\footnotesize \textcolor{black!40}{[$-$1.8, +2.6]}} & {\footnotesize [$-$6.4, $-$4.7]} & {\footnotesize \textcolor{black!40}{[$-$1.2, +0.5]}} \\
\arrayrulecolor{black!25}\midrule[0.3pt]\arrayrulecolor{black}
Anchor soup, merged & 0\% & 0.0 & \textcolor{black!40}{+0.1} & \textcolor{black!40}{0.0} & $-$2.4 & $-$5.7 & +1.6 \\
{\footnotesize 9 $-$ 8} & & & {\footnotesize \textcolor{black!40}{[$-$0.3, +0.5]}} & {\footnotesize \textcolor{black!40}{[$-$0.3, +0.3]}} & {\footnotesize [$-$5.0, 0.0]} & {\footnotesize [$-$6.6, $-$4.8]} & {\footnotesize [+0.6, +2.7]} \\
\arrayrulecolor{black!25}\midrule[0.3pt]\arrayrulecolor{black}
Merge with base & 32\% & +1.2 & +1.8 & +1.9 & $-$7.6 & $-$3.0 & +5.2 \\
{\footnotesize 9 $-$ 7} & & & {\footnotesize [+1.0, +2.6]} & {\footnotesize [+1.3, +2.5]} & {\footnotesize [$-$11.2, $-$3.9]} & {\footnotesize [$-$3.9, $-$2.0]} & {\footnotesize [+3.7, +6.6]} \\
\arrayrulecolor{black!25}\midrule[0.3pt]\arrayrulecolor{black}
Merge, naive control & 40\% & +1.5 & +1.8 & +2.6 & \textcolor{black!40}{+1.0} & \textcolor{black!40}{$-$0.3} & \textcolor{black!40}{+1.1} \\
{\footnotesize 3 $-$ 2} & & & {\footnotesize [+0.9, +2.7]} & {\footnotesize [+1.9, +3.3]} & {\footnotesize \textcolor{black!40}{[$-$2.2, +4.3]}} & {\footnotesize \textcolor{black!40}{[$-$1.1, +0.6]}} & {\footnotesize \textcolor{black!40}{[$-$0.6, +2.8]}} \\
\bottomrule
\end{tabularx}

%% file: tables/refit.tex
\begin{tabular}{@{}lrrrrrr@{}}
\toprule
 & \multicolumn{2}{c}{Served} & \multicolumn{2}{c}{Refit on 100} & \multicolumn{2}{c}{Refit on all} \\
\cmidrule(lr){2-3}\cmidrule(lr){4-5}\cmidrule(l){6-7}
Test set & Dec. & Wrong & Dec. & Wrong & Dec. & Wrong \\
\midrule
\rowcolor{black!7}\multicolumn{7}{l}{\textit{DOU (metadata labels)}} \\
\arrayrulecolor{black!25}\midrule[0.3pt]\arrayrulecolor{black}
Ministry & 68.5 & \textbf{4.5} & 21.9 & \textbf{3.5} & 5.4 & 0.0 \\
\arrayrulecolor{black!25}\midrule[0.3pt]\arrayrulecolor{black}
Type of act & 10.5 & \textbf{5.9} & 1.4 & 0.0 & 1.4 & 0.0 \\
\arrayrulecolor{black!25}\midrule[0.3pt]\arrayrulecolor{black}
\rowcolor{black!7}\multicolumn{7}{l}{\textit{Brasil Participativo (authors' labels)}} \\
\arrayrulecolor{black!25}\midrule[0.3pt]\arrayrulecolor{black}
Ministry & 45.6 & \textbf{28.1} & 4.9 & \textbf{13.2} & 0.9 & \textbf{7.7} \\
\arrayrulecolor{black!25}\midrule[0.3pt]\arrayrulecolor{black}
Thematic axis & 44.3 & \textbf{15.9} & 8.4 & \textbf{4.3} & 4.6 & \textbf{5.9} \\
\arrayrulecolor{black!25}\midrule[0.3pt]\arrayrulecolor{black}
\rowcolor{black!7}\multicolumn{7}{l}{\textit{Knowledge}} \\
\arrayrulecolor{black!25}\midrule[0.3pt]\arrayrulecolor{black}
ENEM & 52.8 & 0.7 & 55.6 & 0.6 & 55.6 & 0.6 \\
\arrayrulecolor{black!25}\midrule[0.3pt]\arrayrulecolor{black}
Global-MMLU & 40.0 & \textbf{7.8} & 20.5 & \textbf{3.2} & 16.3 & \textbf{3.0} \\
\bottomrule
\end{tabular}

%% file: tables/all_models.tex
\begin{tabular}{llrrrrrrrrrrrrrrr}
\toprule
 & & & \multicolumn{11}{c}{The 11 test sets} & \multicolumn{3}{c}{Not in the mean} \\
\cmidrule(lr){4-14}\cmidrule(l){15-17}
Model & Size & Mean & Hate & ToLD & RTE & STS & B2W & Bele & BBQ & DOU-m & DOU-t & BP-m & BP-a & Proc & Norm & Inj$\downarrow$ \\
\midrule
pplx-decider-v1.3 & 27B & \textbf{76.95} & 88.8 & 74.4 & \textbf{94.2} & 66.9 & \textbf{53.6} & \textbf{97.2} & 98.4 & 81.3 & \textbf{67.2} & 55.5 & \textbf{69.0} & 56.2 & 82.0 & 21.1 \\
\arrayrulecolor{black!25}\midrule[0.3pt]\arrayrulecolor{black}
\rowcolor{exmint}\textbf{Martelo-1} & 4B & 75.61 & \textbf{89.1} & \textbf{76.6} & 93.6 & \textbf{68.4} & 52.6 & 92.8 & 99.4 & \textbf{82.9} & 55.2 & 55.3 & 65.9 & 58.8 & 72.8 & 18.0 \\
\arrayrulecolor{black!25}\midrule[0.3pt]\arrayrulecolor{black}
shisa-de-2 & 26B/4B & 74.99 & 86.2 & 74.9 & 93.0 & 63.6 & 48.1 & 96.4 & 99.6 & 81.0 & 58.8 & 55.6 & 67.7 & \textbf{63.0} & \textbf{93.8} & 51.4 \\
\arrayrulecolor{black!25}\midrule[0.3pt]\arrayrulecolor{black}
bobcat-flash-1.2 & 26B/4B & 74.69 & 85.9 & 75.2 & 92.5 & 63.6 & 50.7 & 95.4 & \textbf{99.7} & 78.8 & 54.6 & \textbf{57.6} & 67.4 & 49.7 & 70.2 & 35.2 \\
\arrayrulecolor{black!25}\midrule[0.3pt]\arrayrulecolor{black}
d3-flash & 9B & 72.69 & 78.0 & 76.1 & 93.4 & 63.1 & 49.0 & 96.2 & 88.5 & 73.6 & 57.0 & 56.0 & 68.7 & 45.4 & 63.0 & 17.7 \\
\arrayrulecolor{black!25}\midrule[0.3pt]\arrayrulecolor{black}
synack-decide-26b-a4b & 26B/4B & 72.32 & 82.2 & 76.4 & 91.5 & 47.2 & 46.2 & 94.5 & 97.1 & 79.9 & 55.7 & 57.0 & 67.7 & 46.7 & 78.8 & 38.2 \\
\arrayrulecolor{black!25}\midrule[0.3pt]\arrayrulecolor{black}
rune-26b-a4b-v3 & 26B/4B & 72.09 & 85.8 & 76.3 & 91.4 & 51.4 & 47.6 & 95.7 & 99.3 & 78.4 & 48.1 & 53.3 & 65.6 & 45.0 & 74.1 & 46.5 \\
\arrayrulecolor{black!25}\midrule[0.3pt]\arrayrulecolor{black}
S5-nano (base) & 4B & 71.88 & 88.2 & 76.1 & 85.0 & 57.2 & 51.3 & 90.2 & 97.1 & 79.9 & 49.6 & 51.7 & 64.5 & 16.9 & 65.1 & 54.5 \\
\arrayrulecolor{black!25}\midrule[0.3pt]\arrayrulecolor{black}
pplx-decider-flash-v1.3 & 4B & 71.56 & 82.2 & 71.6 & 92.9 & 63.2 & 50.0 & 94.8 & 94.2 & 65.6 & 51.5 & 54.5 & 66.8 & 37.5 & 66.7 & 39.5 \\
\arrayrulecolor{black!25}\midrule[0.3pt]\arrayrulecolor{black}
Wald-26B-A4B & 26B/4B & 71.48 & 82.6 & 73.1 & 91.7 & 44.7 & 49.6 & 95.6 & 93.0 & 78.9 & 53.2 & 56.3 & 67.6 & 44.7 & 75.1 & \textbf{17.4} \\
\arrayrulecolor{black!25}\midrule[0.3pt]\arrayrulecolor{black}
elephant-1 & 9B & 71.10 & 72.4 & 74.4 & 92.1 & 58.0 & 49.2 & 96.2 & 94.9 & 73.0 & 48.8 & 55.1 & 68.0 & 47.7 & 66.8 & 21.5 \\
\arrayrulecolor{black!25}\midrule[0.3pt]\arrayrulecolor{black}
pplx-decider-flash-v1.2 & 4B & 70.32 & 78.7 & 70.4 & 93.0 & 62.7 & 50.9 & 94.8 & 85.8 & 64.5 & 51.8 & 55.0 & 65.9 & 35.4 & 67.3 & 60.4 \\
\arrayrulecolor{black!25}\midrule[0.3pt]\arrayrulecolor{black}
metask-jev-rain-12B-trained & 12B & 69.81 & 82.4 & 75.8 & 85.2 & 51.0 & 46.5 & 94.6 & 99.4 & 69.5 & 44.6 & 52.7 & 66.1 & 41.6 & 70.1 & 81.3 \\
\arrayrulecolor{black!25}\midrule[0.3pt]\arrayrulecolor{black}
h2o-lightning-4b & 4B & 69.78 & 86.1 & 71.0 & 87.6 & 56.3 & 53.5 & 92.8 & 94.0 & 66.1 & 40.2 & 55.1 & 65.0 & 31.5 & 59.4 & 32.2 \\
\arrayrulecolor{black!25}\midrule[0.3pt]\arrayrulecolor{black}
StandardOne-8B & 8B & 68.85 & 85.0 & 73.0 & 89.5 & 52.5 & 43.5 & 91.8 & 96.1 & 64.2 & 48.0 & 50.9 & 62.8 & 30.8 & 53.1 & 28.9 \\
\arrayrulecolor{black!25}\midrule[0.3pt]\arrayrulecolor{black}
jpt-4b$^{\dagger}$ & 4B & 68.72 & 86.6 & 72.5 & 86.1 & 50.8 & 48.0 & 92.3 & 97.9 & 65.9 & 39.7 & 51.5 & 64.7 & 27.4 & 65.1 & 52.5 \\
\arrayrulecolor{black!25}\midrule[0.3pt]\arrayrulecolor{black}
lev$^{\dagger}$ & 4B & 68.62 & 78.2 & 74.0 & 89.5 & 50.8 & 51.1 & 91.5 & 96.5 & 67.7 & 38.4 & 52.1 & 64.9 & 19.9 & 59.7 & 46.7 \\
\arrayrulecolor{black!25}\midrule[0.3pt]\arrayrulecolor{black}
clef-flash & 9B & 68.57 & 80.8 & 71.0 & 91.4 & 53.4 & 53.2 & 93.7 & 69.4 & 71.7 & 47.8 & 53.3 & 68.5 & 31.8 & 54.0 & 40.7 \\
\arrayrulecolor{black!25}\midrule[0.3pt]\arrayrulecolor{black}
decider-4b$^{\dagger}$ & 4B & 68.15 & 80.0 & 70.0 & 91.2 & 52.8 & 52.4 & 93.1 & 82.8 & 66.2 & 44.5 & 53.1 & 63.6 & 19.8 & 58.4 & 36.4 \\
\arrayrulecolor{black!25}\midrule[0.3pt]\arrayrulecolor{black}
saracura-ptbr-4b$^{\dagger}$ & 4B & 67.83 & 89.0 & 71.0 & 93.0 & 51.2 & 45.3 & 87.7 & 83.3 & 67.9 & 41.2 & 52.6 & 63.8 & 27.0 & 56.9 & 38.5 \\
\arrayrulecolor{black!25}\midrule[0.3pt]\arrayrulecolor{black}
JevK5$^{\dagger}$ & 4B & 67.70 & 83.6 & 71.9 & 89.6 & 44.5 & 50.4 & 93.2 & 96.7 & 62.2 & 34.6 & 52.0 & 65.9 & 22.7 & 58.2 & 40.7 \\
\arrayrulecolor{black!25}\midrule[0.3pt]\arrayrulecolor{black}
hopper-g$^{\dagger}$ & 4B & 67.61 & 78.5 & 73.1 & 87.1 & 54.6 & 48.9 & 91.8 & 97.9 & 62.6 & 35.1 & 49.7 & 64.4 & 27.6 & 57.6 & 21.0 \\
\arrayrulecolor{black!25}\midrule[0.3pt]\arrayrulecolor{black}
kev-4b$^{\dagger}$ & 4B & 66.91 & 81.7 & 73.6 & 92.5 & 50.7 & 50.7 & 74.5 & 87.4 & 68.6 & 39.7 & 51.7 & 65.0 & 14.5 & 51.4 & 30.8 \\
\arrayrulecolor{black!25}\midrule[0.3pt]\arrayrulecolor{black}
NeoHorse-Jev-4B$^{\dagger}$ & 4B & 66.85 & 82.9 & 72.8 & 86.7 & 55.8 & 53.3 & 72.9 & 88.6 & 64.6 & 41.3 & 52.2 & 64.3 & 20.8 & 50.1 & 46.2 \\
\arrayrulecolor{black!25}\midrule[0.3pt]\arrayrulecolor{black}
d1-3B & 3B & 63.51 & 72.1 & 65.3 & 92.5 & 36.5 & 51.6 & 89.8 & 85.3 & 63.0 & 32.4 & 50.1 & 60.0 & 15.5 & 55.2 & 27.0 \\
\arrayrulecolor{black!25}\midrule[0.3pt]\arrayrulecolor{black}
kev-0.8b$^{\dagger}$ & 0.8B & 54.87 & 78.1 & 60.0 & 73.0 & 26.4 & 52.4 & 57.5 & 81.5 & 56.5 & 20.9 & 39.3 & 58.1 & 10.0 & 48.5 & 44.9 \\
\arrayrulecolor{black!25}\midrule[0.3pt]\arrayrulecolor{black}
laya-pt-es-typed$^{\dagger}$ & 0.3B & 40.62 & 68.7 & 59.0 & 86.0 & 20.6 & 42.2 & 32.8 & 28.6 & 27.1 & 14.7 & 30.8 & 36.4 & 0.3 & 50.5 & 54.6 \\
\arrayrulecolor{black!25}\midrule[0.3pt]\arrayrulecolor{black}
laya-multilingual & 0.3B & 39.20 & 71.8 & 61.3 & 83.4 & 22.7 & 24.0 & 33.7 & 28.6 & 30.2 & 25.1 & 30.4 & 20.0 & 2.9 & 49.4 & 56.8 \\
\bottomrule
\end{tabular}

%% file: tables/repos.tex
\begin{tabular}{@{}lll@{\hspace{2em}}lll@{}}
\toprule
Model & Organisation & Revision & Model & Organisation & Revision \\
\midrule
bobcat-flash-1.2 & sanghwa-na & 5fee2418 & lev$^{\dagger}$ & interfaze-ai & 8721908e \\
\arrayrulecolor{black!25}\midrule[0.3pt]\arrayrulecolor{black}
clef-flash & Cloudflare & 8b2e5fd1 & metask-jev-rain-12B-trained & MeTask-Rain & 626eddfc \\
\arrayrulecolor{black!25}\midrule[0.3pt]\arrayrulecolor{black}
d1-3B & LiquidAI & 051bcc46 & NeoHorse-Jev-4B$^{\dagger}$ & TokenRhythm & 434cb21d \\
\arrayrulecolor{black!25}\midrule[0.3pt]\arrayrulecolor{black}
d3-flash & vllm-sr & 13dc1cc8 & pplx-decider-flash-v1.2 & perplexity-ai & 9ff7cf98 \\
\arrayrulecolor{black!25}\midrule[0.3pt]\arrayrulecolor{black}
decider-4b$^{\dagger}$ & Mapika & 585473de & pplx-decider-flash-v1.3 & perplexity-ai & 3df8d577 \\
\arrayrulecolor{black!25}\midrule[0.3pt]\arrayrulecolor{black}
elephant-1 & baselabs & 5494c13e & pplx-decider-v1.3 & perplexity-ai & 1e8da838 \\
\arrayrulecolor{black!25}\midrule[0.3pt]\arrayrulecolor{black}
h2o-lightning-4b & h2oai & e86f8528 & rune-26b-a4b-v3 & surogate & d9507c3d \\
\arrayrulecolor{black!25}\midrule[0.3pt]\arrayrulecolor{black}
hopper-g$^{\dagger}$ & HopitAI & 387b2b39 & S5-nano & maritaca-ai & fe3a3581 \\
\arrayrulecolor{black!25}\midrule[0.3pt]\arrayrulecolor{black}
JevK5$^{\dagger}$ & alibiserikbay & c4f7fdb3 & saracura-ptbr-4b$^{\dagger}$ & felhen-ai & 9b27a7be \\
\arrayrulecolor{black!25}\midrule[0.3pt]\arrayrulecolor{black}
jpt-4b$^{\dagger}$ & kirp & 78312f85 & shisa-de-2 & shisa-ai & fd9f4877 \\
\arrayrulecolor{black!25}\midrule[0.3pt]\arrayrulecolor{black}
kev-0.8b$^{\dagger}$ & jaredpalmer & bf75a6a8 & StandardOne-8B & StandardThinking & ac495d1c \\
\arrayrulecolor{black!25}\midrule[0.3pt]\arrayrulecolor{black}
kev-4b$^{\dagger}$ & jaredpalmer & 6cfce5c2 & synack-decide-26b-a4b & SkyPanther & 173a2c3b \\
\arrayrulecolor{black!25}\midrule[0.3pt]\arrayrulecolor{black}
laya-multilingual & convaiinnovations & 1720e3e3 & Wald-26B-A4B & org2ai & 4a5d0b94 \\
\arrayrulecolor{black!25}\midrule[0.3pt]\arrayrulecolor{black}
laya-pt-es-typed$^{\dagger}$ & telepatia-ai & 0f23acdf &  & &  \\
\bottomrule
\end{tabular}

%% file: tables/tests.tex
\begin{tabular}{llrrr}
\toprule
Model & Size & Public (6) & Records (4) & BBQ-PT \\
\midrule
pplx-decider-v1.3 & 27B & \textcolor{black!40}{$-$0.2 [$-$1.6, +1.1]} & $-$3.7 [$-$4.8, $-$2.5] & +1.5 [+0.5, +2.6] \\
\arrayrulecolor{black!25}\midrule[0.3pt]\arrayrulecolor{black}
pplx-decider-flash-v1.3 & 4B & +5.4 [+3.8, +6.8] & +5.4 [+4.3, +6.5] & +7.9 [+6.0, +9.7] \\
\arrayrulecolor{black!25}\midrule[0.3pt]\arrayrulecolor{black}
pplx-decider-flash-v1.2 & 4B & +6.8 [+5.3, +8.2] & +5.7 [+4.6, +6.8] & +20.5 [+17.8, +23.3] \\
\arrayrulecolor{black!25}\midrule[0.3pt]\arrayrulecolor{black}
h2o-lightning-4b & 4B & +7.3 [+5.8, +8.7] & +8.6 [+7.4, +9.6] & +8.2 [+6.4, +9.9] \\
\arrayrulecolor{black!25}\midrule[0.3pt]\arrayrulecolor{black}
jpt-4b$^{\dagger}$ & 4B & +9.6 [+8.1, +11.0] & +9.8 [+8.6, +10.9] & +2.3 [+1.2, +3.4] \\
\arrayrulecolor{black!25}\midrule[0.3pt]\arrayrulecolor{black}
lev$^{\dagger}$ & 4B & +10.2 [+8.6, +11.8] & +9.4 [+8.3, +10.5] & +4.4 [+3.0, +5.8] \\
\arrayrulecolor{black!25}\midrule[0.3pt]\arrayrulecolor{black}
decider-4b$^{\dagger}$ & 4B & +9.4 [+7.7, +10.9] & +8.3 [+7.3, +9.4] & +25.0 [+22.0, +28.2] \\
\arrayrulecolor{black!25}\midrule[0.3pt]\arrayrulecolor{black}
saracura-ptbr-4b$^{\dagger}$ & 4B & +8.4 [+6.9, +9.9] & +8.8 [+7.7, +10.1] & +24.2 [+21.3, +27.2] \\
\arrayrulecolor{black!25}\midrule[0.3pt]\arrayrulecolor{black}
JevK5$^{\dagger}$ & 4B & +10.3 [+8.7, +11.7] & +11.6 [+10.3, +12.8] & +4.1 [+2.8, +5.5] \\
\arrayrulecolor{black!25}\midrule[0.3pt]\arrayrulecolor{black}
hopper-g$^{\dagger}$ & 4B & +10.8 [+9.1, +12.4] & +12.4 [+11.2, +13.6] & +2.2 [+1.3, +3.4] \\
\arrayrulecolor{black!25}\midrule[0.3pt]\arrayrulecolor{black}
kev-4b$^{\dagger}$ & 4B & +12.1 [+10.4, +13.7] & +8.9 [+7.8, +10.1] & +18.1 [+15.8, +20.8] \\
\arrayrulecolor{black!25}\midrule[0.3pt]\arrayrulecolor{black}
NeoHorse-Jev-4B$^{\dagger}$ & 4B & +12.6 [+10.9, +14.3] & +9.6 [+8.5, +10.8] & +16.2 [+13.8, +18.9] \\
\arrayrulecolor{black!25}\midrule[0.3pt]\arrayrulecolor{black}
d1-3B & 3B & +17.6 [+15.9, +19.2] & +14.1 [+12.8, +15.4] & +21.2 [+18.3, +24.1] \\
\arrayrulecolor{black!25}\midrule[0.3pt]\arrayrulecolor{black}
kev-0.8b$^{\dagger}$ & 0.8B & +33.0 [+31.0, +35.1] & +22.2 [+20.9, +23.6] & +26.9 [+23.9, +29.8] \\
\arrayrulecolor{black!25}\midrule[0.3pt]\arrayrulecolor{black}
laya-pt-es-typed$^{\dagger}$ & 0.3B & +41.1 [+38.5, +43.5] & +39.9 [+38.4, +41.4] & +106.3 [+102.8, +109.8] \\
\arrayrulecolor{black!25}\midrule[0.3pt]\arrayrulecolor{black}
laya-multilingual & 0.3B & +43.2 [+40.9, +45.5] & +41.2 [+39.8, +42.8] & +106.2 [+102.7, +109.8] \\
\bottomrule
\end{tabular}